\documentclass[fleqn,10pt]{wlscirep}
\usepackage{subcaption}
\usepackage{hyperref}
\usepackage{siunitx, booktabs}
\usepackage{pgfplots}
\pgfplotsset{width=10cm,compat=1.9}
\usepackage{colortbl}
\usepackage{multirow}
\usepackage{bbding}
\usepackage{rotating}
\usepackage{array}
\usepackage{changepage}
\usepackage{algorithm}
\usepackage[noend]{algpseudocode}
\usepackage[most]{tcolorbox}
\tcbuselibrary{listingsutf8}
\usepackage[numbers]{natbib}
\usepackage{placeins}
\usepackage{longtable}
\usepackage{lscape}

\usepackage{multirow}

\usepackage{pgfplots}
\pgfplotsset{compat=1.18}

\usepackage{makecell}
\usepackage{array}

\usepackage{tabularx}
\usepackage{booktabs}
\usepackage{makecell}

\usepackage{pifont}

\usepackage{xurl}

\usepackage{tikz}
\usepackage{soul}
\usepackage{xcolor}

\usepackage{tikz}
\usepackage{graphicx}
\usepackage{amsmath}

\usetikzlibrary{
    arrows.meta,
    shapes.geometric,
    calc,
    fit,
    backgrounds
}

\newcommand{\confmatrix}[4]{%
\begin{tikzpicture}[
    font=\sffamily\scriptsize,
    cell/.style={
        minimum width=1.35cm,
        minimum height=1.05cm,
        inner sep=0pt,
        draw=white,
        line width=0.8pt,
        align=center
    }
]

\node[
    cell,
    fill=blue!\fpeval{round(#1/62*75,0)}!white
] at (0,0) {\textbf{#1}};

\node[
    cell,
    fill=blue!\fpeval{round(#2/62*75,0)}!white
] at (1.35,0) {\textbf{#2}};

\node[
    cell,
    fill=blue!\fpeval{round(#3/62*75,0)}!white
] at (0,-1.05) {\textbf{#3}};

\node[
    cell,
    fill=blue!\fpeval{round(#4/62*75,0)}!white
] at (1.35,-1.05) {\textbf{#4}};

\node[font=\scriptsize]
    at (0,0.78) {Incorrect};

\node[font=\scriptsize]
    at (1.35,0.78) {Correct};

\node[font=\scriptsize\bfseries]
    at (0.675,1.18)
    {Symbolic Verification};

\node[anchor=east, font=\scriptsize]
    at (-0.85,0) {Incorrect};

\node[anchor=east, font=\scriptsize]
    at (-0.85,-1.05) {Correct};

\node[
    font=\scriptsize\bfseries,
    rotate=90
] at (-2.15,-0.525)
    {Expert Verification};

\end{tikzpicture}%
}

\definecolor{softyellow}{RGB}{255,244,170}
\sethlcolor{softyellow}

\hypersetup{
    colorlinks=true,
    linkcolor=black,
    citecolor=black,
    urlcolor=blue
}
\title{Neuro-Symbolic Verification and Refinement for LLM-Based Optimisation Modelling}

\author[1,*]{Pivithuru Thejan Amarasinghe}
\author[2]{Su Nguyen}
\author[1]{Yuan Sun}
\author[1]{Damminda Alahakoon}
\affil[1]{Research Center for Data Analytics and Cognition, La Trobe University, Melbourne, 3086, Victoria, Australia}
\affil[2]{College of Business and Law, RMIT University, Melbourne, 3000, Victoria, Australia}

\affil[*]{p.amarasinghe@latrobe.edu.au}


\begin{abstract}

Optimisation supports decision-making across diverse domains, yet translating real-world problems into mathematical models remains expertise-intensive. Large language models (LLMs) offer opportunities to automate this process, but verifying model correctness remains challenging. Manually verifying an entire mathematical model requires significant optimisation expertise, while automated verification often relies on ground-truth models or optimal objective values, which are typically unavailable for real-world problems. Here we propose a neuro-symbolic framework for verifying and refining LLM-generated mathematical models. Problem-specific requirements are extracted as simple textual rules that a human can easily verify, and then transformed into symbolic rules. Each symbolic rule is then checked against the mathematical model using a satisfiability solver. When a rule is violated, the solver identifies the semantic inconsistency and returns a counterexample, which guides the LLM in refining the model iteratively. Experiments on two benchmark datasets show that the framework identifies semantic modelling errors and increases the accuracy of generated models from 82.3\% to 96.8\% and from 30.9\% to 49.1\%. Furthermore, the framework also outperforms four existing feedback-based refinement methods on both datasets.

\end{abstract}

\begin{document}

\flushbottom
\maketitle
\thispagestyle{empty}

\section{Introduction}

Optimisation has a wide range of applications across diverse domains, including production scheduling \citep{dauzere2024flexible}, vehicle routing \citep{toth2002vehicle}, and staff scheduling \citep{ernst2004staff}. By identifying the best course of action under specified objectives and constraints, it can improve operational efficiency, reduce costs, and support effective decision-making. Modelling is a critical step in applying optimisation to real-world problems. The requirements of optimisation problems are often described in natural language. Modelling involves translating these requirements into a mathematical model comprising decision variables, constraints, and an objective function. To obtain a solution to the optimisation problem, the mathematical model is then translated into executable code and solved using an optimisation solver. In this study, we focus on mixed-integer linear programming (MILP) models, which are widely used in practice. The modelling process is often considered a complex, time-consuming, and expertise-intensive task that requires substantial knowledge of both mathematical optimisation and the application domain. Automating this process can therefore reduce the time and expertise required to model optimisation problems, addressing a significant barrier to the practical adoption of optimisation.  

Recent advances in Large language models (LLMs) have demonstrated their growing capabilities in complex reasoning and scientific tasks, including mathematical discovery \citep{romera2024funsearch}, optimisation of scientific experiments \citep{rankovic2026llmoptimizer}, autonomous scientific workflows \citep{shi2026collaborative}, and heuristic generation \citep{gong2026large}. Building on these capabilities, considerable research has explored the use of LLMs to automate modelling. Existing approaches employ techniques such as prompt engineering, retrieval-augmented generation, and agentic architectures \citep{xiao2024chain, jiang2025llmopt, deng2024cafa, jiang2025droc, liu2025optitree, li2025solverllm, liu2025mm}, as well as fine-tuning \citep{jiang2025llmopt, jiang2025large} and reinforcement learning \citep{chen2025solver, xie2025murka, jiang2025large}. In parallel, several benchmark datasets have been introduced to support the development and evaluation of these approaches \citep{huang2025orlm, ramamonjison2022augmenting, huang2025llms, yang2025optibench, wang2025bpp}. These datasets typically contain natural-language problem descriptions accompanied by reference information, such as intermediate modelling steps or optimal objective values.

Alongside advances in automated modelling, increasing attention has been directed towards verifying the correctness of LLM-generated mathematical models. This is particularly important because LLM outputs are not inherently reliable \citep{kalai2026evaluating}, and modelling errors can lead to infeasible or suboptimal solutions. Relying solely on human verification presents significant scalability challenges. Manually verifying large numbers of complex mathematical models is time-consuming, resource-intensive, and prone to human error, making verification a critical bottleneck. To address this challenge, several automated verification approaches have been proposed, including graph-based verification \citep{wang2025orgeval}, equivalence-based verification \citep{zhai2025equivamap}, interactive theorem prover-based verification \citep{robbins2026flare}, and agentic evaluation \citep{zadorojniy2025agent}. In addition, many existing LLM-based modelling studies assess correctness by comparing the objective values obtained from generated solver-executable code against optimal objective values \citep{deng2024cafa, jiang2025droc, liu2026optitree, chen2026solver}. However, most of these approaches rely on reference mathematical models or known optimal objective values for verification. This reliance limits their applicability to real-world optimisation problems, where such information is often unavailable. Moreover, matching the optimal objective value does not necessarily guarantee that the underlying mathematical model accurately represents all problem-specific requirements. These limitations highlight the need for verification approaches that directly assess the semantic correctness of generated mathematical models without requiring reference models or optimal objective values.

Neuro-symbolic AI has increasingly integrated symbolic reasoning with LLMs. This integration combines the generative and reasoning capabilities of LLMs with the explicit, structured, and verifiable knowledge representations offered by symbolic methods. Prominent applications have demonstrated the potential of this integration in complex scientific domains, including addressing long-standing mathematical problems \citep{openai2026navierstokes} and discovering physical laws from observational data \citep{ying2025neural}. In parallel, recent advances in LLMs have demonstrated their capability to extract structured knowledge from scientific texts, including entities and their relationships \citep{dagdelen2024structured}. This highlights the potential of LLMs to transform unstructured textual information into structured knowledge representations. Furthermore, recent research has identified the integration of symbolic AI into modelling and the incorporation of human involvement in high-level verification as promising directions for future research \citep{simchilevi2026democratizing}.

Building on these advances, we propose a neuro-symbolic verification and refinement framework for automated modelling. The framework first \textbf{extracts problem-specific requirements} as textual rules, which are verified by either humans or LLMs for their consistency with the original problem description. These verified textual rules are subsequently converted into symbolic rules, which undergo an additional human- or LLM-based verification step. The resulting symbolic rules are then used to \textbf{formulate mathematical model verification as a satisfiability problem}. A satisfiability solver checks the generated mathematical model against each symbolic rule and \textbf{produces counterexamples} when violations are detected. These counterexamples provide evidence of inconsistencies between the model and the intended problem requirements. The violated rules and their corresponding counterexamples are subsequently provided to an LLM as targeted feedback to \textbf{iteratively refine the mathematical model}.

Our experimental results demonstrate the effectiveness of the proposed neuro-symbolic verification approach in identifying semantic modelling errors. Furthermore, counterexample-guided refinement improves modelling accuracy from 82.3\% to 96.8\% and from 30.9\% to 49.1\% across the evaluated benchmark datasets. To further evaluate the effectiveness of the proposed framework, we compared its performance with four existing feedback-based refinement approaches: ORMind \citep{wang2025ormind}, Self-Refine \citep{madaan2023self}, Autoformulation \citep{astorga2024autoformulation}, and OptiMUS \citep{ahmaditeshnizi2024optimus}. Most of these approaches were specifically developed for automated modelling. However, one was designed as a general-purpose refinement method. These approaches employ various feedback mechanisms to improve generated solutions, including LLM-generated feedback and optimisation solver-based validation. Currently, there are limited neuro-symbolic refinement approaches that are directly comparable to the proposed framework for automated modelling. Therefore, we adapted these existing feedback-based refinement approaches to perform mathematical model refinement under a consistent experimental setting. The comparative results demonstrate that the proposed framework consistently outperforms the alternative approaches across both benchmark datasets, highlighting the effectiveness of integrating symbolic reasoning into the refinement process. Overall, these findings demonstrate the potential of integrating symbolic verification, human-interpretable knowledge, and LLM-based refinement to enhance the correctness and reliability of automated modelling. The main contributions of this research are summarised as follows:

\begin{itemize}
    \item A framework for transforming the semantics of optimisation problems described in natural language into verified textual and symbolic knowledge through hybrid human-LLM verification. The framework enables the accurate representation of problem-specific requirements in both human-interpretable and machine-verifiable forms.
    
    \item A rule-based verification approach that leverages satisfiability checking to detect semantic inconsistencies in mathematical models. The approach generates diagnostic counterexamples when violations are detected and operates without requiring ground-truth mathematical models.

    \item A neuro-symbolic refinement approach that leverages violated symbolic rules and their corresponding counterexamples as targeted feedback to iteratively refine mathematical models. Experimental results demonstrate the effectiveness of the proposed approach in improving modelling accuracy across the evaluated benchmark datasets.
\end{itemize}

\section{Results}

\begin{figure*}[!t]
\centering

\definecolor{panelbg}{RGB}{247,249,251}
\definecolor{panelborder}{RGB}{170,180,188}
\definecolor{modulebg}{RGB}{235,241,246}
\definecolor{moduleborder}{RGB}{83,105,121}
\definecolor{workflowbg}{RGB}{249,249,247}
\definecolor{textcol}{RGB}{35,35,35}
\definecolor{arrowcol}{RGB}{75,75,75}
\definecolor{accent}{RGB}{67,101,124}

\resizebox{\textwidth}{!}{%
\begin{tikzpicture}[
    font=\normalsize,
    text=textcol,
    >={Stealth[length=2mm]},
    flowarrow/.style={
        ->,
        draw=arrowcol,
        line width=0.65pt
    },
    flowbox/.style={
        rectangle,
        rounded corners=2pt,
        draw=moduleborder,
        line width=0.65pt,
        align=center,
        inner sep=4pt,
        font=\bfseries
    },
    flowdecision/.style={
        diamond,
        aspect=2.2,
        draw=moduleborder,
        fill=white,
        line width=0.65pt,
        align=center,
        inner sep=1pt,
        font=\bfseries
    }
]

\foreach \x in {0,4.2,8.4,12.6,16.8} {
    \filldraw[
        fill=panelbg,
        draw=panelborder,
        line width=0.5pt,
        rounded corners=5pt
    ]
    (\x,0) rectangle ({\x+4},7.8);
}

\node[font=\bfseries\normalsize,text=accent]
at (2,7.35) {(a) Model generation};

\node[font=\bfseries\normalsize,text=accent]
at (6.2,7.35) {(b) Textual rules};

\node[font=\bfseries\normalsize,text=accent]
at (10.4,7.35) {(c) Symbolic rules};

% \node[font=\bfseries\normalsize,text=accent]
% at (14.6,7.35) {(d) Rule-based verification};

\node[font=\bfseries\normalsize,text=accent,align=center]
at (14.6,7.2) {(d) Rule-based\\verification};

\node[font=\bfseries\normalsize,text=accent]
at (18.8,7.35) {(e) Model refinement};

\node[align=center]
(a1) at (2,6.40)
{Problem description};

\node[
    draw=moduleborder,
    fill=modulebg,
    rounded corners=2pt,
    line width=0.65pt,
    minimum width=2.65cm,
    minimum height=0.75cm,
    align=center,
    font=\bfseries
] (a2) at (2,5.45)
{LLM};

\draw[flowarrow] (a1.south) -- (a2.north);

% Base model moved downward to make arrow visible
\node[align=center]
(a3) at (2,4.25)
{Base mathematical\\model};

\draw[flowarrow]
(a2.south) -- (a3.north);

% JSON box moved slightly downward
\node[
    draw=moduleborder,
    dashed,
    fill=white,
    rounded corners=3pt,
    line width=0.55pt,
    minimum width=3.20cm,
    minimum height=2.05cm,
    align=left,
    font=\ttfamily\scriptsize
] (a4) at (2,2.35)
{
variables: \{...\}\\
constraints: [...]\\
objective: \{\\
\quad sense: ...\\
\quad expr: ...\\
\}
};

\draw[flowarrow]
(a3.south) -- (a4.north);

\node[align=center]
(b1) at (6.2,6.40)
{Problem description};

\node[
    draw=moduleborder,
    fill=modulebg,
    rounded corners=2pt,
    line width=0.65pt,
    minimum width=2.65cm,
    minimum height=0.75cm,
    align=center,
    font=\bfseries
] (b2) at (6.2,5.45)
{LLM};

\draw[flowarrow] (b1) -- (b2);

\node[align=center]
(b3) at (6.2,4.40)
{Textual rules};

\draw[flowarrow] (b2) -- (b3);

\node[
    draw=moduleborder,
    fill=white,
    rounded corners=2pt,
    line width=0.65pt,
    minimum width=3.10cm,
    minimum height=0.75cm,
    align=center,
    font=\bfseries
] (b4) at (6.2,3.10)
{Verification\\(Human or LLM)};

\draw[flowarrow] (b3) -- (b4);

\node[align=center]
(b5) at (6.2,1.95)
{Verified textual rules};

\draw[flowarrow] (b4) -- (b5);

\node[align=center]
(c1) at (10.4,6.30)
{
Verified textual rules\\
+\\
Base mathematical model
};

\node[
    draw=moduleborder,
    fill=modulebg,
    rounded corners=2pt,
    line width=0.65pt,
    minimum width=3.10cm,
    minimum height=0.95cm,
    align=center,
    font=\bfseries
] (c2) at (10.4,4.80)
{LLM\\Symbolic conversion};

\draw[flowarrow] (c1) -- (c2);

\node[align=center]
(c3) at (10.4,3.70)
{Symbolic rules};

\draw[flowarrow] (c2) -- (c3);

\node[
    draw=moduleborder,
    fill=white,
    rounded corners=2pt,
    line width=0.65pt,
    minimum width=3.10cm,
    minimum height=0.75cm,
    align=center,
    font=\bfseries
] (c4) at (10.4,2.55)
{Verification\\(Human or LLM)};

\draw[flowarrow] (c3) -- (c4);

\node[align=center]
(c5) at (10.4,1.35)
{Verified symbolic rules};

\draw[flowarrow] (c4) -- (c5);

\node[align=center]
(d1) at (14.6,6.00)
{
Verified symbolic rules\\
+\\
Base mathematical model
};

\node[
    draw=moduleborder,
    fill=modulebg,
    rounded corners=2pt,
    line width=0.65pt,
    minimum width=3.20cm,
    minimum height=0.75cm,
    align=center,
    font=\bfseries
] (d2) at (14.6,4.10)
{Satisfiability solver};

\draw[flowarrow] (d1) -- (d2);

\node[align=center]
(d3) at (14.6,3.10)
{Issues};

\draw[flowarrow] (d2) -- (d3);

\node[
    draw=moduleborder,
    dashed,
    fill=white,
    rounded corners=3pt,
    line width=0.55pt,
    minimum width=3.20cm,
    minimum height=1.45cm,
    align=left,
    font=\ttfamily\scriptsize
] (d4) at (14.6,1.90)
{
counterexample: ...\\
base model: ...\\
rule: ...
};

\draw[flowarrow] (d3) -- (d4);

\node[align=center]
(e1) at (18.8,5.90)
{
Problem description\\
+\\
Base mathematical model\\
+\\
Issues
};

\node[
    draw=moduleborder,
    fill=modulebg,
    rounded corners=2pt,
    line width=0.65pt,
    minimum width=2.65cm,
    minimum height=0.75cm,
    align=center,
    font=\bfseries
] (e2) at (18.8,3.55)
{LLM};

\draw[flowarrow] (e1) -- (e2);

\node[align=center]
(e3) at (18.8,2.20)
{Revised mathematical\\model};

\draw[flowarrow] (e2) -- (e3);

\filldraw[
    fill=workflowbg,
    draw=panelborder,
    line width=0.5pt,
    rounded corners=5pt
]
(1.0,-8.55) rectangle (19.8,-0.40);

\node[
    anchor=center,
    font=\bfseries\normalsize,
    text=accent,
    align=center
] at (10.4,-0.85)
{(f) Iterative model refinement};

\begin{scope}[xshift=0.4cm]

\filldraw[
    fill=panelbg,
    draw=panelborder,
    line width=0.5pt,
    rounded corners=5pt
]
(4.0,-3.05) rectangle (17.0,-1.15);

\node[
    font=\bfseries\normalsize,
    text=accent
] at (10.5,-1.48)
{Rule types (processed in order)};

\node[
    flowbox,
    fill=modulebg,
    minimum width=3.3cm,
    minimum height=0.85cm
] (fvar) at (6.0,-2.35)
{1. Variable rules};

\node[
    flowbox,
    fill=modulebg,
    minimum width=3.3cm,
    minimum height=0.85cm
] (fcon) at (10.5,-2.35)
{2. Constraint rules};

\node[
    flowbox,
    fill=modulebg,
    minimum width=3.3cm,
    minimum height=0.85cm
] (fobj) at (15.0,-2.35)
{3. Objective rules};

\draw[flowarrow]
(fvar.east) -- (fcon.west);

\draw[flowarrow]
(fcon.east) -- (fobj.west);

\node[
    flowbox,
    fill=white,
    minimum width=2.5cm,
    minimum height=0.85cm
] (fmodel) at (2.0,-4.15)
{Mathematical\\model};

\node[
    flowbox,
    fill=white,
    minimum width=5.2cm,
    minimum height=0.85cm
] (fvalidate) at (7.0,-4.15)
{Validate mathematical model\\against current rule type};

\draw[flowarrow]
(fmodel.east) -- (fvalidate.west);

\node[
    flowdecision,
    minimum width=2.4cm,
    minimum height=1.35cm
] (fissues) at (7.0,-5.95)
{Issues?};

\draw[flowarrow]
(fvalidate.south) -- (fissues.north);

\node[
    flowbox,
    fill=modulebg,
    minimum width=3.0cm,
    minimum height=0.85cm
] (frefine) at (11.0,-5.95)
{Refine model\\to fix issues};

\draw[flowarrow]
(fissues.east) --
node[above,font=\bfseries]{Yes}
(frefine.west);

\node[
    flowdecision,
    minimum width=2.7cm,
    minimum height=1.5cm
] (fattempts) at (16.0,-5.95)
{Attempts\\$\boldsymbol{< R_{\max}}$?};

\draw[flowarrow]
(frefine.east) -- (fattempts.west);

% Retry loop
\draw[flowarrow]
(fattempts.north)
-- (16.0,-4.15)
-- (fvalidate.east);

\node[font=\bfseries]
at (16.35,-4.85)
{Yes};

\node[
    flowbox,
    fill=white,
    minimum width=4.8cm,
    minimum height=0.85cm
] (fnext) at (7.0,-7.85)
{Move to next rule type};

\draw[flowarrow]
(fissues.south) --
node[right,font=\bfseries]{No}
(fnext.north);

\draw[flowarrow]
(fattempts.south)
-- (16.0,-7.15)
-- (8.5,-7.15)
-- (8.5,-7.425);

\node[font=\bfseries]
at (16.35,-6.85)
{No};

\node[
    flowbox,
    fill=modulebg,
    minimum width=3.8cm,
    minimum height=0.85cm
] (ffinal) at (16.0,-7.85)
{Final\\mathematical model};

\draw[flowarrow]
(fnext.east) -- (ffinal.west);

\end{scope}

\end{tikzpicture}%
}

\caption{
Neuro-symbolic model refinement framework.
(a) An LLM generates a base mathematical model from the
optimisation problem description.
(b) The LLM generates textual rules, which are verified
by a human or an LLM to produce verified textual rules.
(c) The verified textual rules are converted into symbolic
rules by an LLM, followed by human- or LLM-based verification
to produce verified symbolic rules.
(d) The verified symbolic rules and base mathematical model
are evaluated using a satisfiability solver to identify
semantic inconsistencies and generate counterexamples.
(e) The identified issues, problem description, and base
mathematical model are provided to an LLM to generate a
revised mathematical model.
(f) Variable, constraint, and objective rules are processed
sequentially, with iterative verification and refinement
continuing until no issues remain or the maximum number
of refinement attempts, $R_{\max}$, is reached.
}
\label{fig:fig_3}
\end{figure*}
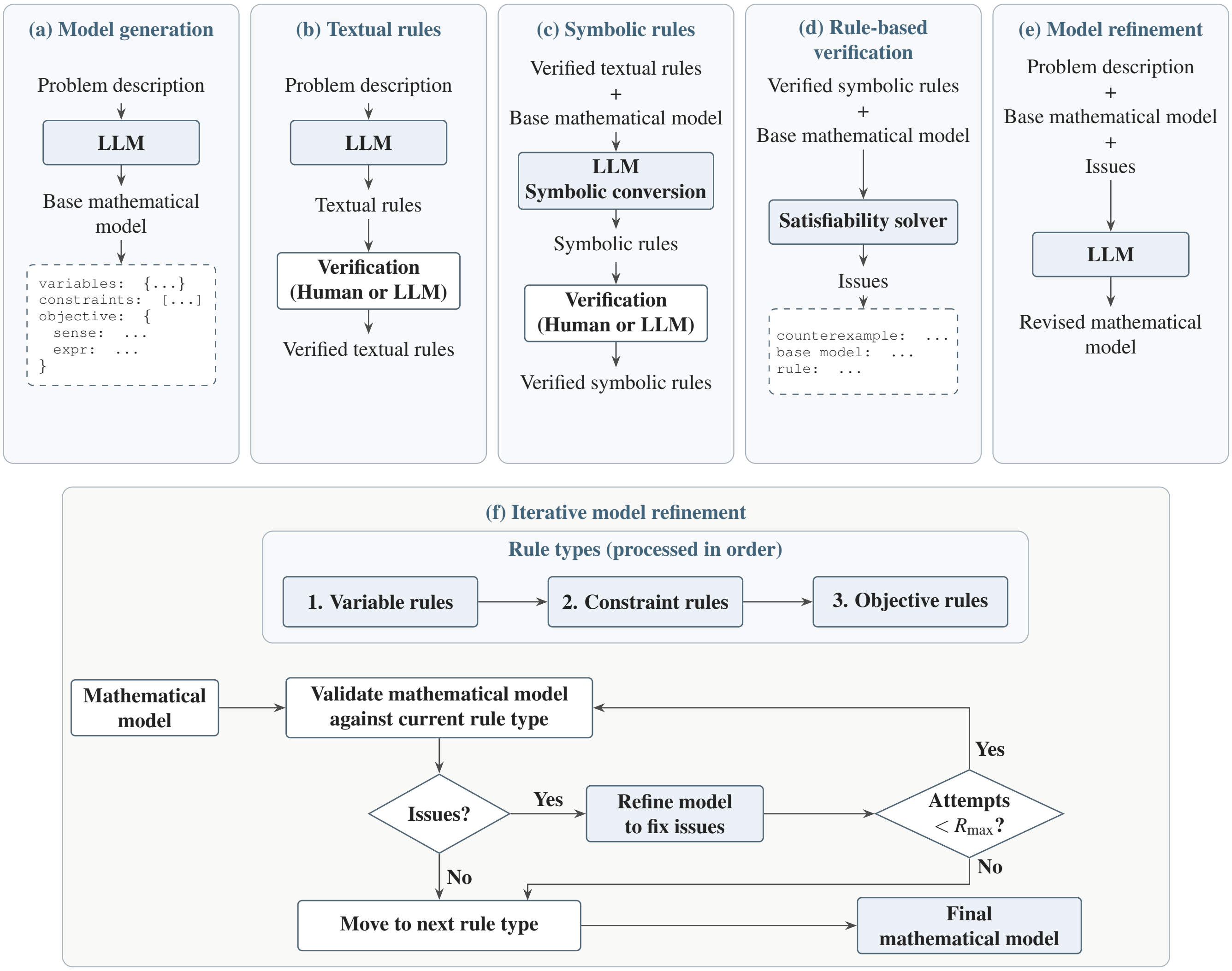

The proposed approach consists of three main components: rule generation, rule-based verification of mathematical models, and feedback-guided model refinement, as illustrated in Figure \ref{fig:fig_3}. In the rule-generation component, an LLM extracts textual rules from the optimisation problem description. For example, in a production scheduling problem, a textual rule specifying that each machine can process only one job at a time can help identify missing or incorrect machine-capacity constraints in the generated mathematical model. Each textual rule is individually verified by using one of the options: a human or an LLM, to check that it accurately represents the intended problem requirements. The verified textual rules are then translated into symbolic rules using an LLM. Each generated symbolic rule undergoes an additional verification step by either a human or an LLM to examine its correctness. Unless otherwise specified, the experiments presented in this paper use human-verified textual rules and their corresponding human-verified symbolic rules. The impact of human versus LLM-based verification in rule generation is examined separately in \S \ref{human_in_the_loop}. In the rule-based verification component, the generated mathematical model is checked against each symbolic rule using a satisfiability solver. When a rule violation is detected, the solver produces a counterexample demonstrating the inconsistency between the mathematical model and the corresponding rule. Finally, in the feedback-guided refinement component, the violated symbolic rules and their corresponding counterexamples are provided to an LLM as targeted feedback. The LLM leverages this feedback to iteratively refine the mathematical model. The proposed approach is implemented as a structured LLM-based workflow rather than an autonomous AI agent. This design provides greater control over individual stages of verification and refinement while enhancing the explainability and reliability of the overall process. To facilitate the interpretation of the framework and experimental results, the key terminology used throughout this study is summarised in Table \ref{tab:terminology}.

\begin{table*}[!t]
\centering
\caption{
Definitions of key terms used in the proposed neuro-symbolic verification and refinement framework.
}
\label{tab:terminology}

\small
\renewcommand{\arraystretch}{1.25}

\begin{tabularx}{\textwidth}{@{}p{0.27\textwidth}X@{}}
\toprule
\textbf{Term} & \textbf{Definition} \\
\midrule

Base mathematical model & The initial mathematical model generated by an LLM from the problem description, also referred to as the base model throughout this paper.
\\
Human verification & The process by which a human verifies whether individual textual or symbolic rules accurately represent the requirements of the original problem description. This process does not involve assessing the correctness of the entire mathematical model.
\\
Variable rules & Symbolic rules used to verify whether the decision variables in a mathematical model satisfy the specified requirements, including variable types and bounds.
\\
Constraint rules & Symbolic rules used to verify whether the constraints in a mathematical model accurately represent the requirements specified in the problem description.
\\
Objective rules & Symbolic rules used to verify whether the objective function of a mathematical model accurately represents the optimisation objective specified in the problem description.
\\
$R_{max}$ & The maximum number of refinement attempts allowed for the mathematical model, set to 2 in the experiments reported in this paper.
\\
Revised model & The mathematical model obtained after refining the base mathematical model using feedback from symbolic verification.
\\
Rule sarisfiability & The proportion of problem-specific symbolic rules satisfied by the generated mathematical models.
\\
Expert verification & The process by which a human expert evaluates the correctness of a mathematical model or solver-executable code. This evaluation involves assessing whether the model or code accurately represents the requirements specified in the problem description.
\\
Direct transformation & The process of generating solver-executable code directly from a natural-language optimisation problem description using an LLM.
\\
Objective-value-based verification & The process of comparing the objective value obtained by executing the generated solver-executable code with the corresponding ground-truth optimal objective value.
\\
\bottomrule
\end{tabularx}
\end{table*}

\subsection{Counterexample-guided feedback improves optimisation model generation}

\begin{figure*}[!t]
\centering

\begin{tikzpicture}

\begin{axis}[
    name=lpwp,
    xbar,
    width=0.43\textwidth,
    height=6.5cm,
    bar width=12pt,
    bar shift=0pt,
    xmin=0,
    xmax=115,
    ymin=0.5,
    ymax=6.5,
    ytick={1,2,3,4,5,6},
    yticklabels={
        \shortstack{Revised Model},
        ORMind,
        Self-Refine,
        Autoformulation,
        OptiMUS,
        Base Model
    },
    yticklabel style={
        font=\scriptsize,
        align=center
    },
    xtick={0,20,40,60,80,100},
    xlabel={Accuracy (\%)},
    grid=major,
    grid style={dashed,gray!25},
    axis x line*=bottom,
    axis y line*=left,
    point meta=x,
    nodes near coords,
    nodes near coords style={
        font=\scriptsize,
        anchor=west,
        xshift=2pt,
        /pgf/number format/fixed,
        /pgf/number format/precision=2
    }
]

% Baseline approaches
\addplot[
    fill=gray!45,
    draw=black!40
] coordinates {
    (82.26,6)
    (80.65,5)
    (80.65,4)
    (85.48,3)
    (87.10,2)
};

% Proposed Neuro-Symbolic approach
\addplot[
    fill=blue!70,
    draw=black!40
] coordinates {
    (96.77,1)
};

\end{axis}

\begin{axis}[
    name=industryor,
    at={(lpwp.east)},
    anchor=west,
    xshift=3.0cm,
    xbar,
    width=0.43\textwidth,
    height=6.5cm,
    bar width=12pt,
    bar shift=0pt,
    xmin=0,
    xmax=115,
    ymin=0.5,
    ymax=6.5,
    ytick={1,2,3,4,5,6},
    yticklabels={
        \shortstack{Revised Model},
        ORMind,
        Self-Refine,
        Autoformulation,
        OptiMUS,
        Base Model
    },
    yticklabel style={
        font=\scriptsize,
        align=center
    },
    xtick={0,20,40,60,80,100},
    xlabel={Accuracy (\%)},
    grid=major,
    grid style={dashed,gray!25},
    axis x line*=bottom,
    axis y line*=left,
    point meta=x,
    nodes near coords,
    nodes near coords style={
        font=\scriptsize,
        anchor=west,
        xshift=2pt,
        /pgf/number format/fixed,
        /pgf/number format/precision=2
    }
]

% Baseline approaches
\addplot[
    fill=gray!45,
    draw=black!40
] coordinates {
    (30.91,6)
    (36.36,5)
    (38.18,4)
    (43.64,3)
    (45.45,2)
};

% Proposed Neuro-Symbolic approach
\addplot[
    fill=blue!70,
    draw=black!40
] coordinates {
    (49.09,1)
};

\end{axis}

\node[
    anchor=north,
    font=\small
] at ([yshift=-1.0cm]lpwp.south)
{\textbf{(a) LPWP.}};

\node[
    anchor=north,
    font=\small
] at ([yshift=-1.0cm]industryor.south)
{\textbf{(b) IndustryOR.}};

\end{tikzpicture}

\caption{
Expert verification accuracy of mathematical models across the (a) LPWP and (b) IndustryOR datasets. The proposed neuro-symbolic refinement framework is evaluated against the base models and four alternative refinement approaches adapted from existing methods: Self-Refine, ORMind, Autoformulation, and OptiMUS. GPT-5 Nano was used as the underlying LLM for all approaches.
}
\label{fig:model_refinement_performance_comparison}
\end{figure*}
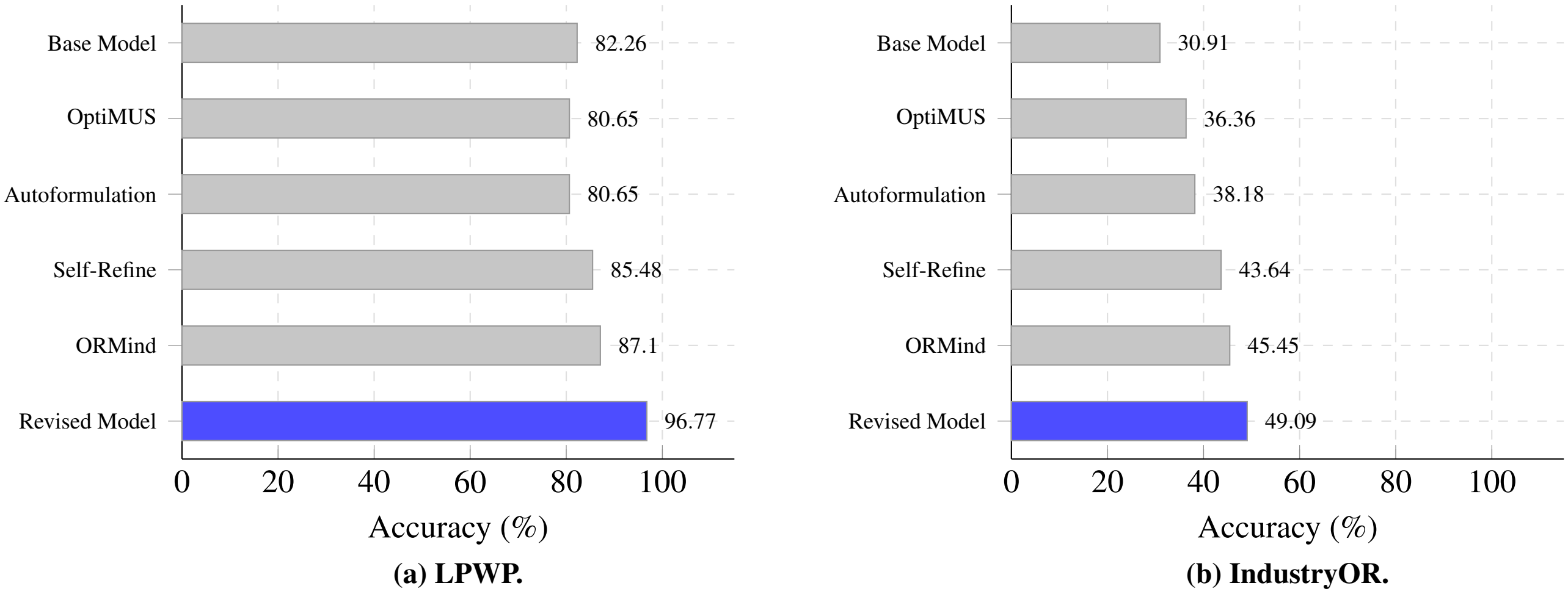

Figure~\ref{fig:model_refinement_performance_comparison} compares the accuracy of the proposed neuro-symbolic refinement framework with four existing approaches across the LPWP and IndustryOR datasets. The proposed framework consistently achieved the highest accuracy across both datasets. On the LPWP dataset, accuracy increased from 82.26\% to 96.77\%. Similarly, on the IndustryOR dataset, accuracy increased from 30.91\% to 49.09\%. Although the selected existing approaches were not specifically designed to refine mathematical models, they were adapted for mathematical model refinement to enable a comparative evaluation. Among these approaches, ORMind achieved the highest accuracy on both datasets, reaching 87.10\% on LPWP and 45.45\% on IndustryOR, followed by Self-Refine with 85.48\% and 43.64\%, respectively. Autoformulation and OptiMUS demonstrated comparatively lower performance, particularly on the more challenging IndustryOR dataset. Notably, the proposed neuro-symbolic refinement framework outperformed the best-performing alternative, ORMind. These findings highlight the effectiveness of integrating symbolic verification and counterexample-guided refinement into LLM-based modelling.

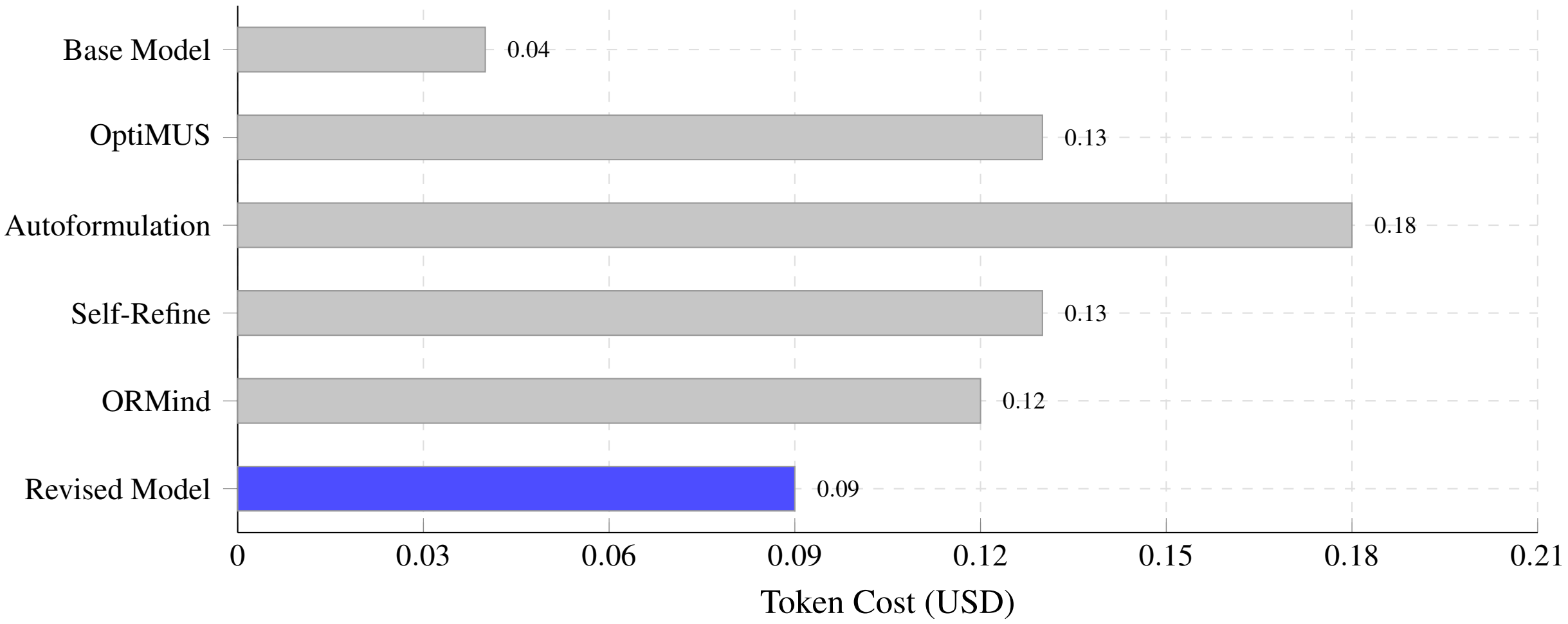
\begin{figure}[!t]
\centering
\begin{tikzpicture}
\begin{axis}[
    xbar,
    width=0.85\linewidth,
    height=7.0cm,
    bar width=13pt,
    bar shift=0pt,
    xlabel={Token Cost (USD)},
    xmin=0,
    xmax=0.21,
    xtick={0,0.03,0.06,0.09,0.12,0.15,0.18,0.21},
    xticklabel style={
        font=\small,
        /pgf/number format/fixed,
        /pgf/number format/precision=2
    },
    ymin=0.5,
    ymax=6.5,
    ytick={1,2,3,4,5,6},
    yticklabels={
        \shortstack{Revised Model},
        ORMind,
        Self-Refine,
        Autoformulation,
        OptiMUS,
        Base Model
    },
    yticklabel style={
        font=\small,
        align=center
    },
    grid=major,
    grid style={dashed,gray!25},
    axis x line*=bottom,
    axis y line*=left,
    point meta=x,
    nodes near coords,
    nodes near coords style={
        font=\scriptsize,
        anchor=west,
        xshift=3pt,
        /pgf/number format/fixed,
        /pgf/number format/precision=2
    }
]

% Baseline approaches
\addplot[
    fill=gray!45,
    draw=black!40
] coordinates {
    (0.04,6)
    (0.13,5)
    (0.18,4)
    (0.13,3)
    (0.12,2)
};

% Proposed Neuro-Symbolic approach
\addplot[
    fill=blue!70,
    draw=black!40
] coordinates {
    (0.09,1)
};

\end{axis}
\end{tikzpicture}

\caption{
Comparison of LLM token costs across the base model, Self-Refine, ORMind, Autoformulation, OptiMUS, and the proposed neuro-symbolic refinement framework. GPT-5 Nano was used as the underlying LLM for all approaches.
}
\label{fig:industryor_token_cost}
\end{figure}

To support a fair comparison with existing approaches, we evaluated the LLM token costs of the proposed neuro-symbolic refinement framework and the existing approaches on the IndustryOR dataset. The results are presented in Figure~\ref{fig:industryor_token_cost}. The base model has the lowest token cost of 0.04 USD, while the proposed framework has a cost of 0.09 USD due to the additional refinement processes. Among the existing approaches, ORMind incurred a cost of 0.12 USD, followed by Self-Refine and OptiMUS at 0.13 USD each, and Autoformulation at 0.18 USD. Although token costs varied across the approaches, they remained within a relatively comparable range. These findings indicate that the accuracies achieved by the proposed framework, as shown in Figure~\ref{fig:model_refinement_performance_comparison}, were not attributable to higher LLM token expenditure. This provides additional context for interpreting the comparative accuracy results.

\subsection{Impact of human-in-the-loop verification}
\label{human_in_the_loop}

\begin{figure*}[!t]
\centering
\begin{tikzpicture}
\begin{axis}[
    ybar,
    width=0.62\textwidth,
    height=0.20\textwidth,
    bar width=19pt,
    ylabel={Accuracy (\%)},
    xmin=0.5,
    xmax=4.5,
    ymin=0,
    ymax=100,
    xtick={1,2,3,4},
    xticklabels={
        {\shortstack{Base\\Model}},
        {\shortstack{Text: LLM\\+\\Symbolic: LLM}},
        {\shortstack{Text: Human\\+\\Symbolic: LLM}},
        {\shortstack{Text: Human\\+\\Symbolic: Human}}
    },
    xticklabel style={
        font=\scriptsize,
        align=center
    },
    ylabel style={
        font=\small
    },
    yticklabel style={
        font=\scriptsize
    },
    ytick={0,20,40,60,80,100},
    ymajorgrids=true,
    grid style={dashed,gray!30},
    nodes near coords,
    nodes near coords style={
        font=\scriptsize,
        yshift=2pt
    }
]

\addplot[
    ybar,
    bar shift=0pt,
    fill=blue!65,
    draw=black
] coordinates {
    (1,30.91)
};

\addplot[
    ybar,
    bar shift=0pt,
    fill=blue!65,
    draw=black
] coordinates {
    (2,34.55)
};

\addplot[
    ybar,
    bar shift=0pt,
    fill=blue!65,
    draw=black
] coordinates {
    (3,45.45)
};

\addplot[
    ybar,
    bar shift=0pt,
    fill=blue!65,
    draw=black
] coordinates {
    (4,49.09)
};

\end{axis}
\end{tikzpicture}

\caption{
Expert verification accuracies of the base and revised mathematical models on the IndustryOR dataset. The revised models are obtained under three configurations for verifying the generated rules: LLM-based verification of both textual and symbolic rules, human verification of textual rules combined with LLM-based verification of symbolic rules, and human verification of both textual and symbolic rules.
}
\label{fig:rule_verification_approaches}
\end{figure*}
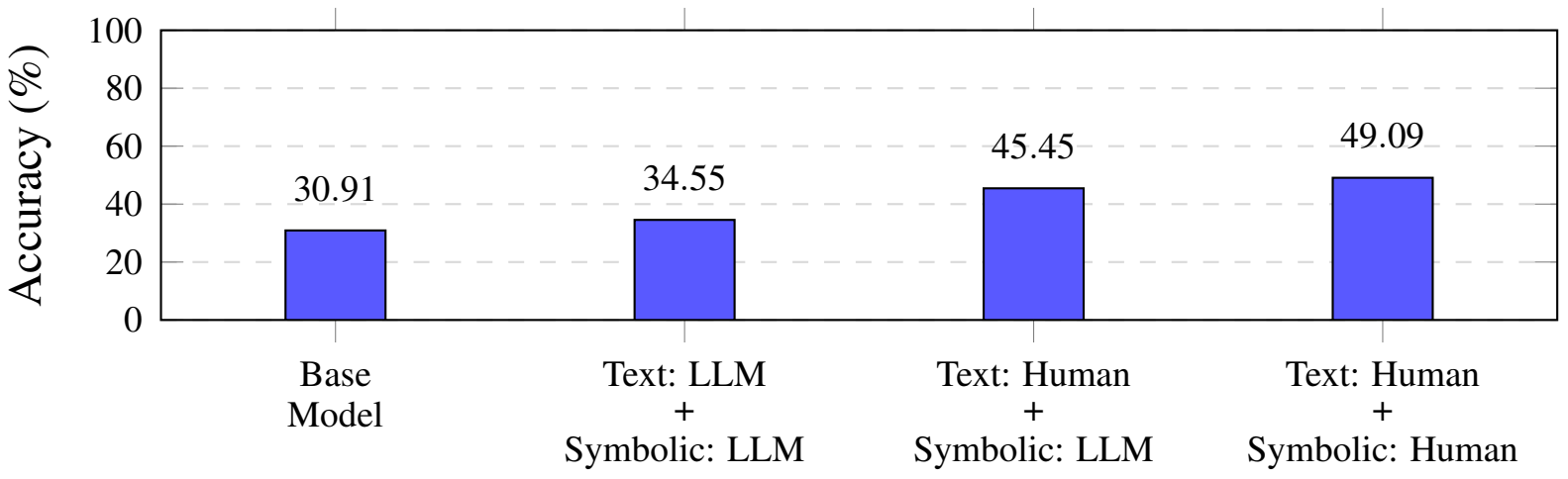

In the proposed neuro-symbolic verification and refinement framework, human intervention can be incorporated at two stages in rule generation: textual rule verification and symbolic rule verification. Alternatively, both verification tasks can be performed by LLMs, enabling the framework to operate without human intervention. To investigate the impact of human involvement, we evaluated different rule verification configurations on the IndustryOR dataset. The performance of each configuration was assessed using the expert verification accuracy of the resulting mathematical models. The results are presented in Figure \ref{fig:rule_verification_approaches}. The base mathematical models, generated without symbolic verification or refinement, achieved an expert verification accuracy of $30.91\%$. When both textual and symbolic rules were verified by LLMs, the accuracy of the revised models increased to $34.55\%$. This indicates that the fully automated configuration provides a modest improvement in modelling accuracy over the base models. However, introducing human verification at the textual rule level while retaining LLM-based symbolic rule verification substantially increased modelling accuracy to $45.45\%$. This highlights the importance of ensuring the correctness of textual rules before converting them into symbolic representations. Finally, incorporating human verification at both the textual and symbolic rule levels further increased modelling accuracy to $49.09\%$. However, this configuration yielded only a modest further improvement over the configuration combining human verification of textual rules with LLM-based verification of symbolic rules. These findings highlight the importance of human involvement in improving modelling accuracy. In particular, human verification at the textual rule level contributes more substantially to improvements in modelling accuracy than additional human verification at the symbolic rule level.

\subsection{Symbolic knowledge captures optimisation semantics}

In Figure \ref{fig:fig_1}, the highlighted phrases in the problem description represent the key semantic requirements that must be accurately captured in the mathematical model. One of the major challenges in LLM-based modelling is ensuring that these requirements are correctly identified and translated into decision variables, constraints, and the objective function. Verifying the correctness of an entire mathematical model is challenging,  whether it is generated by an LLM or a human. It requires assessing whether all relevant requirements specified in the original problem description are accurately represented in the mathematical model. Therefore, such verification typically requires expertise in mathematical optimisation. To address this challenge, our approach decomposes the key semantic requirements of the problem into individual textual rules, as illustrated in Figure \ref{fig:fig_1}. These rules are expressed in simple, concise natural language, allowing each requirement to be verified independently against the original problem description. Rather than examining a complete mathematical model, human verifiers can assess the correctness of individual textual rules without requiring extensive optimisation expertise. This decomposition also facilitates LLM-based verification by presenting the problem requirements as simpler, more focused statements. The corresponding symbolic rules, generated from the verified textual rules, are also illustrated in Figure \ref{fig:fig_1}. Unlike textual rules, symbolic rules involve mathematical notation and expressions, making their verification more challenging for individuals without optimisation expertise. However, LLMs with strong mathematical reasoning capabilities offer a promising alternative for verifying these rules. They can interpret structured mathematical representations and assess whether they accurately capture the semantics of the corresponding textual rules.

The generated symbolic rules can also be leveraged to verify the correctness of LLM-generated mathematical models. Although these rules may not fully capture all aspects of a mathematical model, they can identify semantic inconsistencies when the model violates the specified rules. Figure~\ref{fig:symbolic_confusion_matrices} presents the confusion matrices for the base and revised mathematical models on the LPWP and IndustryOR datasets. These matrices illustrate the agreement between symbolic verification outcomes and expert verification results. For the LPWP dataset, symbolic verification demonstrated strong agreement with expert verification, correctly classifying 60 out of 62 base models and 60 out of 62 revised models. For the IndustryOR dataset, symbolic verification correctly classified 50 out of 55 base models and 44 out of 55 revised models. Although the overall agreement decreased following refinement, the number of true positives increased from 14 to 26. However, the number of false positives increased from 2 to 10, indicating that symbolic verification failed to detect certain semantic modelling errors. Further investigation of the false negatives observed on the IndustryOR dataset revealed that they resulted from inconsistencies in variable naming. These inconsistencies could potentially be addressed by employing an LLM with stronger reasoning capabilities during the refinement process. These findings demonstrate the potential of symbolic verification as an automated mechanism for assessing the correctness of mathematical models.

\begin{figure*}[!t]
\centering

\begin{tikzpicture}[
    font=\sffamily,
    line width=0.5pt
]

% ============================================================
% Outer frame and section dividers
% ============================================================

% Reduced overall height from 9.0 cm to 8.5 cm
\draw (0,0) rectangle (16,-8.5);

% Section dividers
\draw (0,-2.0) -- (16,-2.0);
\draw (0,-3.85) -- (16,-3.85);

% ============================================================
% Problem Description
% ============================================================

\node[
    font=\bfseries\small
] at (8,-0.23)
{Problem Description};

\node[
    anchor=north west,
    text width=15.6cm,
    align=justify,
    inner sep=0pt,
    font=\footnotesize
] at (0.2,-0.55)
{
A furniture store orders chairs from manufacturers A, B, and C
at costs of \$50, \$45, and \$40 per chair, respectively, with
the objective of minimising total cost. Each order from A
contains 15 chairs, while each order from B or C contains
10 chairs, and the number of orders must be an integer.
\hl{The store must order between 100 and 500 chairs.}
\hl{If chairs are ordered from A, at least 10 chairs must
also be ordered from B.}
\hl{If chairs are ordered from B, chairs must also be
ordered from C.}
};

% ============================================================
% Textual Rules
% ============================================================

\node[
    font=\bfseries\small
] at (8,-2.23)
{Textual Rules};

% Rule 1
\node[
    text width=3.55cm,
    align=center,
    font=\footnotesize
] at (2,-3.05)
{
At least 100 chairs must be
ordered from A, B, and C.
};

% Rule 2
\node[
    text width=3.55cm,
    align=center,
    font=\footnotesize
] at (6,-3.05)
{
At most 500 chairs can be
ordered from A, B, and C.
};

% Rule 3
\node[
    text width=3.55cm,
    align=center,
    font=\footnotesize
] at (10,-3.05)
{
Ordering from A requires
at least one order from B.
};

% Rule 4
\node[
    text width=3.55cm,
    align=center,
    font=\footnotesize
] at (14,-3.05)
{
Ordering from B requires
at least one order from C.
};

% ============================================================
% Symbolic Rules
% ============================================================

\node[
    font=\bfseries\small
] at (8,-4.08)
{Symbolic Rules};

% ------------------------------------------------------------
% Symbolic Rule 1
% ------------------------------------------------------------

\node[
    anchor=north west,
    text width=3.6cm,
    align=left,
    inner sep=0pt,
    font=\ttfamily\scriptsize,
    execute at begin node=\linespread{0.90}\selectfont
] at (0.2,-4.55)
{
\{\\
\hspace{0.1cm}variables: \{\\
\hspace{0.25cm}x\_1: int,\\
\hspace{0.25cm}x\_2: int,\\
\hspace{0.25cm}x\_3: int\\
\hspace{0.1cm}\},\\[2pt]
\hspace{0.1cm}constraints: [\\
\hspace{0.25cm}15*x\_1 + 10*x\_2 +\\
\hspace{0.25cm}10*x\_3 >= 100\\
\hspace{0.1cm}]\\
\}
};

% ------------------------------------------------------------
% Symbolic Rule 2
% ------------------------------------------------------------

\node[
    anchor=north west,
    text width=3.6cm,
    align=left,
    inner sep=0pt,
    font=\ttfamily\scriptsize,
    execute at begin node=\linespread{0.90}\selectfont
] at (4.2,-4.55)
{
\{\\
\hspace{0.1cm}variables: \{\\
\hspace{0.25cm}x\_1: int,\\
\hspace{0.25cm}x\_2: int,\\
\hspace{0.25cm}x\_3: int\\
\hspace{0.1cm}\},\\[2pt]
\hspace{0.1cm}constraints: [\\
\hspace{0.25cm}15*x\_1 + 10*x\_2 +\\
\hspace{0.25cm}10*x\_3 <= 500\\
\hspace{0.1cm}]\\
\}
};

% ------------------------------------------------------------
% Symbolic Rule 3
% ------------------------------------------------------------

\node[
    anchor=north west,
    text width=3.6cm,
    align=left,
    inner sep=0pt,
    font=\ttfamily\scriptsize,
    execute at begin node=\linespread{0.90}\selectfont
] at (8.2,-4.55)
{
\{\\
\hspace{0.1cm}variables: \{\\
\hspace{0.25cm}x\_1: int,\\
\hspace{0.25cm}x\_2: int,\\
\hspace{0.25cm}x\_4: binary,\\
\hspace{0.25cm}x\_5: binary\\
\hspace{0.1cm}\},\\[2pt]
\hspace{0.1cm}constraints: [\\
\hspace{0.25cm}x\_1 <= 33*x\_4,\\
\hspace{0.25cm}x\_2 <= 50*x\_5,\\
\hspace{0.25cm}x\_1 >= x\_4,\\
\hspace{0.25cm}x\_2 >= x\_5,\\
\hspace{0.25cm}x\_5 >= x\_4\\
\hspace{0.1cm}]\\
\}
};

% ------------------------------------------------------------
% Symbolic Rule 4
% ------------------------------------------------------------

\node[
    anchor=north west,
    text width=3.6cm,
    align=left,
    inner sep=0pt,
    font=\ttfamily\scriptsize,
    execute at begin node=\linespread{0.90}\selectfont
] at (12.2,-4.55)
{
\{\\
\hspace{0.1cm}variables: \{\\
\hspace{0.25cm}x\_2: int,\\
\hspace{0.25cm}x\_3: int,\\
\hspace{0.25cm}x\_5: binary,\\
\hspace{0.25cm}x\_6: binary\\
\hspace{0.1cm}\},\\[2pt]
\hspace{0.1cm}constraints: [\\
\hspace{0.25cm}x\_2 <= 50*x\_5,\\
\hspace{0.25cm}x\_3 <= 50*x\_6,\\
\hspace{0.25cm}x\_2 >= x\_5,\\
\hspace{0.25cm}x\_3 >= x\_6,\\
\hspace{0.25cm}x\_6 >= x\_5\\
\hspace{0.1cm}]\\
\}
};

\end{tikzpicture}

\caption{ Example illustrating how semantic knowledge contained in an optimisation problem description is captured as textual rules and subsequently converted into symbolic rules for automated evaluation. The highlighted sections indicate the critical knowledge required to model and solve the optimisation problem. The textual rules demonstrate how an LLM translates this knowledge into simple, human-readable rules that can be readily verified. Finally, the symbolic rules demonstrate how the LLM converts each verified textual rule into a corresponding symbolic form for automated evaluation.
}
\label{fig:fig_1}

\end{figure*}

\begin{figure*}[!t]
\centering

% ---------------- LPWP Base ----------------
\begin{subfigure}[t]{0.48\textwidth}
\centering
\confmatrix{9}{2}{0}{51}
\caption{LPWP -- Base Model}
\label{fig:lpwp_base_cm}
\end{subfigure}%
\hfill
% ---------------- LPWP Revised ----------------
\begin{subfigure}[t]{0.48\textwidth}
\centering
\confmatrix{0}{2}{0}{60}
\caption{LPWP -- Revised Model}
\label{fig:lpwp_revised_cm}
\end{subfigure}

\vspace{0.35cm}

% ---------------- IndustryOR Base ----------------
\begin{subfigure}[t]{0.48\textwidth}
\centering
\confmatrix{36}{2}{3}{14}
\caption{IndustryOR -- Base Model}
\label{fig:industryor_base_cm}
\end{subfigure}%
\hfill
% ---------------- IndustryOR Revised ----------------
\begin{subfigure}[t]{0.48\textwidth}
\centering
\confmatrix{18}{10}{1}{26}
\caption{IndustryOR -- Revised Model}
\label{fig:industryor_revised_cm}
\end{subfigure}

\caption{
Confusion matrices comparing symbolic and expert verification outcomes for the base and revised mathematical models on the LPWP and IndustryOR datasets. Rows represent expert verification results, while columns represent symbolic verification results.
}
\label{fig:symbolic_confusion_matrices}
\end{figure*}

\subsection{Ablation study}

\subsubsection{Impact of mathematical models}

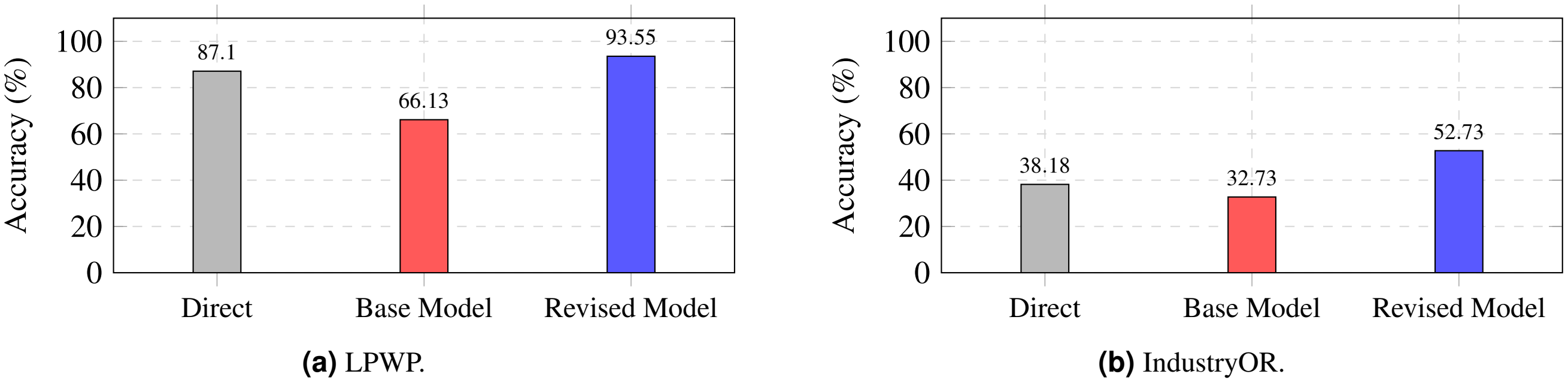
\begin{figure*}[!t]
\centering

% ============================================================
% (a) LPWP - Expert Verification
% ============================================================
\begin{subfigure}[t]{0.48\textwidth}
\centering

\begin{tikzpicture}
\begin{axis}[
    ybar,
    bar shift=0pt,
    width=\linewidth,
    height=0.52\linewidth,
    bar width=15pt,
    ylabel={Accuracy (\%)},
    symbolic x coords={Direct,Base,Revised},
    xtick={Direct,Base,Revised},
    xticklabels={Direct,Base Model,Revised Model},
    xticklabel style={
        font=\small,
        align=center
    },
    ymin=0,
    ymax=110,
    ytick={0,20,40,60,80,100},
    enlarge x limits=0.25,
    grid=major,
    grid style={dashed,gray!30},
    nodes near coords,
    nodes near coords style={font=\scriptsize}
]

% Direct Transformation
\addplot[
    fill=gray!55,
    draw=black
] coordinates {
    (Direct,87.10)
};

% Base Model
\addplot[
    fill=red!65,
    draw=black
] coordinates {
    (Base,66.13)
};

% Revised Model
\addplot[
    fill=blue!65,
    draw=black
] coordinates {
    (Revised,93.55)
};

\end{axis}
\end{tikzpicture}

\caption{LPWP.}
\label{fig:lpwp_transformation_expert}

\end{subfigure}
\hfill
% ============================================================
% (b) IndustryOR - Expert Verification
% ============================================================
\begin{subfigure}[t]{0.48\textwidth}
\centering

\begin{tikzpicture}
\begin{axis}[
    ybar,
    bar shift=0pt,
    width=\linewidth,
    height=0.52\linewidth,
    bar width=15pt,
    ylabel={Accuracy (\%)},
    symbolic x coords={Direct,Base,Revised},
    xtick={Direct,Base,Revised},
    xticklabels={Direct,Base Model,Revised Model},
    xticklabel style={
        font=\small,
        align=center
    },
    ymin=0,
    ymax=110,
    ytick={0,20,40,60,80,100},
    enlarge x limits=0.25,
    grid=major,
    grid style={dashed,gray!30},
    nodes near coords,
    nodes near coords style={font=\scriptsize}
]

% Direct Transformation
\addplot[
    fill=gray!55,
    draw=black
] coordinates {
    (Direct,38.18)
};

% Base Model
\addplot[
    fill=red!65,
    draw=black
] coordinates {
    (Base,32.73)
};

% Revised Model
\addplot[
    fill=blue!65,
    draw=black
] coordinates {
    (Revised,52.73)
};

\end{axis}
\end{tikzpicture}

\caption{IndustryOR.}
\label{fig:industryor_transformation_expert}

\end{subfigure}

% ============================================================
% Overall Caption
% ============================================================
\caption{
Expert verification accuracy of solver-executable code generated using different transformation approaches on the (a) LPWP and (b) IndustryOR datasets. Direct transformation generates solver-executable code directly from the problem description. In contrast, model-mediated transformation generates solver-executable code using both the problem description and a mathematical model, which can be either the base or the revised model. GPT-5 Nano was used to generate solver-executable code across all three approaches. Grey bars represent direct transformation, red bars represent transformation using the base models, and blue bars represent transformation using the revised models.
}
\label{fig:gurobi_transformation_comparison}
\end{figure*}

An important aspect of solving optimisation problems is the generation of solver-executable code. With advances in LLMs, it has become possible to generate solver-executable code directly from natural language problem descriptions. This approach bypasses the explicit modelling stage. To investigate the impact of incorporating mathematical models into LLM-based solver-executable code generation, we evaluated three approaches. The first approach generates solver-executable code directly from the problem description. The second approach uses the problem description together with the base model, while the third uses the problem description together with the revised model. The correctness of the generated solver-executable code was assessed through expert verification, and the results are presented in Figure \ref{fig:gurobi_transformation_comparison}. For the LPWP dataset, direct generation achieved an expert verification accuracy of $87.10\%$. In contrast, using the base models achieved a lower accuracy of $66.13\%$. However, using the revised models increased accuracy to $93.55\%$, outperforming direct generation. A similar trend was observed on the IndustryOR dataset, where direct generation achieved an accuracy of $38.18\%$. Using the base models reduced the accuracy to $32.73\%$. However, using the revised models increased accuracy to $52.73\%$, exceeding the direct generation. Consequently, generating solver-executable code from refined models achieves higher accuracy than direct generation from natural language descriptions.

\subsubsection{Impact of LLM selection on refinement performance and cost}

To investigate the impact of LLM capabilities on base model generation and subsequent refinement, we conducted additional experiments using different combinations of LLMs. The results are presented in Table~\ref{tab:issue_fixer_comparison}. The evaluation was also extended to include models from another commercial LLM provider to examine the effectiveness of the proposed framework across different model families. In addition to modelling performance, we measured the associated LLM costs to analyse the trade-offs between model capability, refinement effectiveness, and cost efficiency. Each configuration was evaluated using two automated metrics. The first uses objective-value-based verification , while the second uses rule satisfiability. Expert verification was not conducted for these experiments due to the substantial human effort required to assess all combinations of base and revised models.

\begin{itemize}
    \item \textbf{GPT-5 Nano as the base model}: Without refinement, GPT-5 Nano achieved an accuracy of $54.55\%$ and a rule satisfiability of $29.09\%$. The total LLM cost for the entire dataset was USD $0.04$. Refinement using GPT-5 Nano increased accuracy to $67.27\%$ and the rule satisfiability to $65.45\%$. These improvements were achieved while maintaining a low total LLM cost of USD $0.09$ for the entire dataset. Employing more capable refinement models yielded further improvements. Refinement using GPT-5 increased accuracy to $83.64\%$ and the rule satisfiability to $98.18\%$. Claude Sonnet 4.6 achieved the same accuracy but a slightly lower rule satisfiability of $94.55\%$. Similarly, Claude Opus 4.8 achieved an accuracy of $83.64\%$ while attaining $100\%$ rule satisfiability. However, these performance gains were accompanied by higher total LLM costs, ranging from USD $1.40$ to USD $3.22$ for the entire dataset.
    
    \item \textbf{GPT-5 as the base model}: Without refinement, GPT-5 achieved an accuracy of $74.55\%$ and a rule satisfiability of $47.27\%$. The total LLM cost for the entire dataset was USD $1.00$. Refinement using GPT-5 Nano increased rule satisfiability to $69.09\%$, while accuracy remained unchanged. In contrast, refinement using GPT-5 increased accuracy to $90.91\%$, representing the highest accuracy achieved across all evaluated configurations. The rule satisfiability also increased substantially to $96.36\%$. Refinement using GPT-5.5 and the Claude models also improved both evaluation metrics. These configurations achieved accuracies ranging from $81.82\%$ to $87.27\%$, with a rule satisfiability of $94.55\%$ across all three configurations.
    
    \item \textbf{GPT-5.5 as the base model}: Without refinement, GPT-5.5 achieved an accuracy of $78.18\%$ and a rule satisfiability of $56.36\%$. The total LLM cost for the entire dataset was USD $1.59$. Refinement using GPT-5 increased accuracy to $87.27\%$ and rule satisfiability to $96.36\%$. Refinement using GPT-5.5 achieved the same accuracy but a slightly lower rule satisfiability of $94.55\%$. Refinement using Claude Sonnet 4.6 and Claude Opus 4.8 achieved a rule satisfiability of $98.18\%$ in both cases. However, Claude Opus 4.8 achieved a higher accuracy of $87.27\%$, compared with $83.64\%$ for Claude Sonnet 4.6.
    
    \item \textbf{Claude Sonnet 4.6 as the base model}: Without refinement, Claude Sonnet 4.6 achieved an accuracy of $69.09\%$ and rule satisfiability of $47.27\%$. Refinement using Claude Sonnet 4.6 increased accuracy to $85.45\%$ and rule satisfiability to $94.55\%$. These results demonstrate substantial improvements in both evaluation metrics.
    
    \item \textbf{Claude Opus 4.8 as the base model}: Without refinement, Claude Opus 4.8 achieved an accuracy of $78.18\%$ and rule satisfiability of $47.27\%$. Following refinement, rule satisfiability ranged from $74.55\%$ to $94.55\%$, depending on the refinement model used.
\end{itemize}

\begin{table}[!t]
\centering
\caption{
Comparison of objective-based accuracy, rule satisfiability, and cost across different base models and model refinement configurations. To evaluate objective-based accuracy, each generated mathematical model was first translated into solver-executable Python code using GPT-5 Nano. The resulting code was then executed using the Gurobi Optimiser to obtain the optimal objective value. The resulting optimal objective value was compared with the corresponding ground-truth objective value. Rule satisfiability was evaluated using the Z3 satisfiability solver to determine whether the generated mathematical models satisfied the corresponding symbolic rules. The total LLM cost was calculated by summing the input and output token costs incurred during base model generation and subsequent model refinement.
}
\label{tab:issue_fixer_comparison}
\begin{tabular}{lcccc}
\hline
\makecell{\textbf{Base Mathematical}\\ \textbf{Model}} &
\makecell{\textbf{Model}\\ \textbf{Refinement}} &
\makecell{\textbf{Objective}\\ \textbf{Accuracy (\%)}} &
\makecell{\textbf{Rule}\\ \textbf{Satisfiability (\%)}} &
\makecell{\textbf{Cost}\\ \textbf{(USD)}} \\
\hline
GPT-5 Nano & \multicolumn{1}{c}{\texttimes} & 54.55 & 29.09 & 0.04 \\
GPT-5 Nano & GPT-5 Nano                     & 67.27 & 65.45 & 0.09 \\
GPT-5 Nano & GPT-5                          & 83.64 & 98.18 & 1.40 \\
GPT-5 Nano & GPT-5.5                        & 76.36 & 90.91 & 3.11 \\
GPT-5 Nano & Claude-sonnet-4.6               & 83.64 & 94.55 & 2.02 \\
GPT-5 Nano & Claude-opus-4.8                & 83.64 & \textbf{100.00} & 3.22 \\
\hline
GPT-5      & \multicolumn{1}{c}{\texttimes} & 74.55 & 47.27 & 1.00 \\
GPT-5      & GPT-5 Nano                     & 74.55 & 69.09 & 1.06 \\
GPT-5 & GPT-5                          & \textbf{90.91} & 96.36 & 2.07 \\
GPT-5 & GPT-5.5                        & 81.82 & 94.55 & 3.36 \\
GPT-5 & Claude-sonnet-4.6                        & 85.45 & 94.55 & 2.51 \\
GPT-5 & Claude-opus-4.8                        & 87.27 & 94.55 & 3.68 \\
\hline
GPT-5.5      & \multicolumn{1}{c}{\texttimes} & 78.18 & 56.36 & 1.59 \\
GPT-5.5      & GPT-5 Nano                   & 80.00 & 78.18 & 1.63 \\
GPT-5.5 & GPT-5                          & 87.27 & 96.36 & 2.43 \\
GPT-5.5 & GPT-5.5                          & 87.27 & 94.55 & 3.2 \\
GPT-5.5 & Claude-sonnet-4.6                 & 83.64 & 98.18 & 2.94 \\
GPT-5.5 & Claude-opus-4.8                  & 87.27 & 98.18 & 3.64 \\
\hline
Claude-sonnet-4.6 & \multicolumn{1}{c}{\texttimes}     & 69.09 & 47.27 & 1.29 \\
Claude-sonnet-4.6 & Claude-sonnet-4.6     & 85.45 & 94.55 & 3.36 \\
Claude-sonnet-4.6 & Claude-opus-4.8     & 81.82 & 96.36 & 4.44 \\
Claude-sonnet-4.6 & GPT-5 Nano            & 72.73 & 69.09 & 1.34 \\
Claude-sonnet-4.6 & GPT-5            & 78.18 & 94.55 & 2.39 \\
Claude-sonnet-4.6 & GPT-5.5             & 85.45 & 92.73 & 3.89 \\
\hline
Claude-opus-4.8 & \multicolumn{1}{c}{\texttimes}      & 78.18 & 47.27 & 1.64 \\
Claude-opus-4.8 & Claude-sonnet-4.6      & 81.82 & 94.55 & 3.22 \\
Claude-opus-4.8 & Claude-opus-4.8      & 81.82 & 94.55 & 4.24 \\
Claude-opus-4.8 & GPT-5 Nano     & 74.55 & 74.55 & 1.69 \\
Claude-opus-4.8 & GPT-5      & 81.82 & 92.73 & 2.61 \\
Claude-opus-4.8 & GPT-5.5      & 81.82 & 92.73 & 3.79 \\
\hline
\end{tabular}
\end{table}

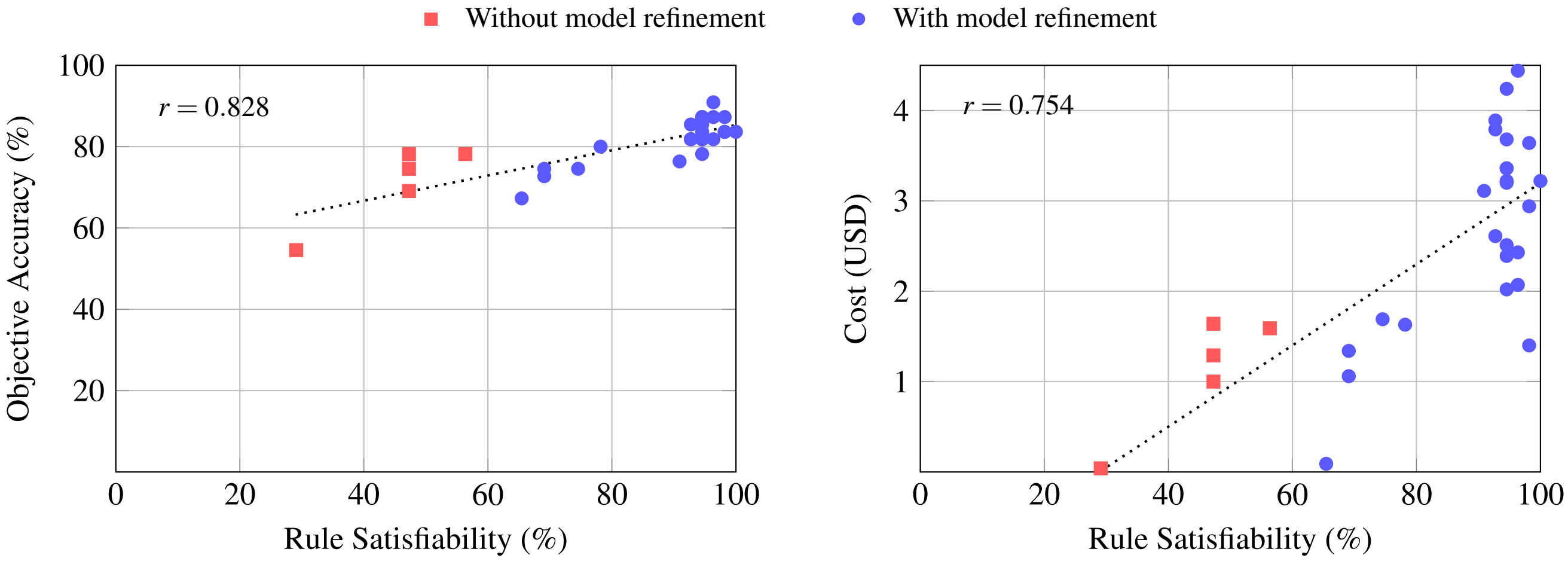
\begin{figure*}[!t]
\centering

% =========================================================
% ONE COMMON LEGEND AT TOP
% =========================================================
\begin{tikzpicture}
    \node[
        draw=none,
        inner sep=0pt,
        font=\small
    ] {
        \tikz[baseline=-0.6ex]
            \node[
                rectangle,
                fill=red!65,
                minimum size=4pt,
                inner sep=0pt
            ] {};
        \hspace{0.15cm}
        Without model refinement
        \hspace{0.8cm}
        \tikz[baseline=-0.6ex]
            \node[
                circle,
                fill=blue!65,
                minimum size=4pt,
                inner sep=0pt
            ] {};
        \hspace{0.15cm}
        With model refinement
    };
\end{tikzpicture}

\vspace{0.15cm}

% =========================================================
% (a) Rule Satisfiability vs Objective Accuracy
% =========================================================
\begin{subfigure}[t]{0.48\textwidth}
\centering

\begin{tikzpicture}
\begin{axis}[
    width=\linewidth,
    height=0.72\linewidth,
    xlabel={Rule Satisfiability (\%)},
    ylabel={Objective Accuracy (\%)},
    xmin=0,
    xmax=100,
    ymin=0,
    ymax=100,
    xtick={0,20,40,60,80,100},
    ytick={20,40,60,80,100},
    grid=major,
    mark size=2.0pt
]

% ---------------------------------------------------------
% Without model refinement
% ---------------------------------------------------------
\addplot[
    only marks,
    mark=square*,
    red!65
]
coordinates {
    (29.09,54.55)
    (47.27,74.55)
    (56.36,78.18)
    (47.27,69.09)
    (47.27,78.18)
};

% ---------------------------------------------------------
% With model refinement
% ---------------------------------------------------------
\addplot[
    only marks,
    mark=*,
    blue!65
]
coordinates {
    (65.45,67.27)
    (98.18,83.64)
    (90.91,76.36)
    (94.55,83.64)
    (100.00,83.64)

    (69.09,74.55)
    (96.36,90.91)
    (94.55,81.82)
    (94.55,85.45)
    (94.55,87.27)

    (78.18,80.00)
    (96.36,87.27)
    (94.55,87.27)
    (98.18,83.64)
    (98.18,87.27)

    (94.55,85.45)
    (96.36,81.82)
    (69.09,72.73)
    (94.55,78.18)
    (92.73,85.45)

    (94.55,81.82)
    (94.55,81.82)
    (74.55,74.55)
    (92.73,81.82)
    (92.73,81.82)
};

% ---------------------------------------------------------
% Linear regression
% y = 0.3101x + 54.2871
% ---------------------------------------------------------
\addplot[
    black,
    thick,
    dotted,
    domain=29:100,
    samples=100
]
{0.3101*x + 54.2871};

% Correlation coefficient
\node[
    anchor=north west,
    font=\small
] at (axis cs:5,95)
{$r = 0.828$};

\end{axis}
\end{tikzpicture}

\caption{Rule satisfiability vs.\ objective accuracy.}
\label{fig:rule_objective_relationship}

\end{subfigure}
\hfill
% =========================================================
% (b) Rule Satisfiability vs Cost
% =========================================================
\begin{subfigure}[t]{0.48\textwidth}
\centering

\begin{tikzpicture}
\begin{axis}[
    width=\linewidth,
    height=0.72\linewidth,
    xlabel={Rule Satisfiability (\%)},
    ylabel={Cost (USD)},
    xmin=0,
    xmax=100,
    ymin=0,
    ymax=4.5,
    xtick={0,20,40,60,80,100},
    ytick={1,2,3,4},
    grid=major,
    mark size=2.0pt
]

% ---------------------------------------------------------
% Without model refinement
% ---------------------------------------------------------
\addplot[
    only marks,
    mark=square*,
    red!65
]
coordinates {
    (29.09,0.04)
    (47.27,1.00)
    (56.36,1.59)
    (47.27,1.29)
    (47.27,1.64)
};

% ---------------------------------------------------------
% With model refinement
% ---------------------------------------------------------
\addplot[
    only marks,
    mark=*,
    blue!65
]
coordinates {
    (65.45,0.09)
    (98.18,1.40)
    (90.91,3.11)
    (94.55,2.02)
    (100.00,3.22)

    (69.09,1.06)
    (96.36,2.07)
    (94.55,3.36)
    (94.55,2.51)
    (94.55,3.68)

    (78.18,1.63)
    (96.36,2.43)
    (94.55,3.20)
    (98.18,2.94)
    (98.18,3.64)

    (94.55,3.36)
    (96.36,4.44)
    (69.09,1.34)
    (94.55,2.39)
    (92.73,3.89)

    (94.55,3.22)
    (94.55,4.24)
    (74.55,1.69)
    (92.73,2.61)
    (92.73,3.79)
};

% ---------------------------------------------------------
% Linear regression
% y = 0.04494x - 1.2964
% ---------------------------------------------------------
\addplot[
    black,
    thick,
    dotted,
    domain=29:100,
    samples=100
]
{0.0449413*x - 1.2964};

% Correlation coefficient
\node[
    anchor=north west,
    font=\small
] at (axis cs:5,4.3)
{$r = 0.754$};

\end{axis}
\end{tikzpicture}

\caption{Rule satisfiability vs.\ cost.}
\label{fig:rule_cost_relationship}

\end{subfigure}

% =========================================================
% Overall Caption
% =========================================================
\caption{
(a) Relationship between rule satisfiability and objective-based accuracy across different mathematical model configurations. (b) Relationship between rule satisfiability and cost across different mathematical model configurations. Red squares represent mathematical models without refinement, whereas blue circles represent models after refinement. The dotted lines indicate linear regression trends, and $r$ denotes the Pearson correlation coefficient. Rule satisfiability was evaluated using the Z3 satisfiability solver. For objective-based evaluation, each mathematical model was translated into Gurobi-executable Python code using GPT-5 Nano. The resulting code was executed, and the obtained optimal objective value was compared with the corresponding ground-truth objective value. Cost was calculated based on the input and output token costs incurred during base model generation and model refinement.
}
\label{fig:rule_relationships}
\end{figure*}

Figure~\ref{fig:rule_objective_relationship} illustrates the relationship between rule satisfiability and objective-value-based accuracy across the evaluated model configurations. A strong positive correlation is observed, with a Pearson correlation coefficient of $0.828$, indicating that higher rule satisfiability is generally associated with higher accuracy. The unrefined models exhibit relatively low rule satisfiability , ranging from approximately $29\%$ to $56\%$. Their corresponding objective-value-based accuracies range from approximately $55\%$ to $78\%$. In contrast, most refined models are clustered in the upper-right region of the figure, with rule satisfiability generally exceeding $90\%$ and accuracy predominantly exceeding $80\%$. This pattern suggests that the proposed refinement process improves the consistency of mathematical models with problem-specific symbolic rules. It also improves the objective-value-based accuracy of the corresponding solver-executable code. However, some refined models achieve rule satisfiability above $90\%$, while their corresponding objective-value-based accuracies vary considerably, ranging from approximately $76\%$ to $91\%$. This variation highlights an important distinction between the two evaluation metrics. Rule satisfiability directly assesses the consistency of the generated mathematical model with the symbolic rules. In contrast, objective-value-based accuracy depends not only on the correctness of the mathematical model but also on its accurate translation into solver-executable code. Consequently, errors introduced during code generation can reduce accuracy even when the underlying mathematical model achieves high rule satisfiability. This limitation is particularly relevant to our experimental setting, as GPT-5 Nano was used to generate solver-executable code across all evaluated configurations.

Figure~\ref{fig:rule_cost_relationship} illustrates the relationship between rule satisfiability and the total LLM cost incurred during mathematical model generation and subsequent refinement. A strong positive correlation is observed, with a Pearson correlation coefficient of $0.754$, indicating that higher costs are generally associated with higher rule satisfiability. Without refinement, total LLM costs remain below USD $2.00$ for the entire dataset. In contrast, refinement increased the total LLM costs to approximately USD $1.50$--$4.50$ for the entire dataset. Notably, several refinement configurations achieve rule satisfiability above $90\%$ at total LLM costs ranging from USD $2.00$ to USD $3.00$ for the entire dataset. In contrast, some configurations incurring costs above USD $4.00$ achieve comparable or even lower rule satisfiability. 

\section{Discussion}

\subsection{Main findings}

Our findings demonstrate that neuro-symbolic verification and refinement can improve the accuracy of LLM-generated mathematical models for optimisation problems. In particular, symbolic verification enables the identification of semantic inconsistencies in generated mathematical models. Counterexample-guided refinement subsequently facilitates the correction of these inconsistencies. The proposed neuro-symbolic framework consistently achieved higher modelling accuracy than existing feedback-based refinement approaches adapted for modelling. These findings highlight the effectiveness of incorporating symbolic reasoning into the mathematical model refinement process. Furthermore, our findings demonstrate that the semantics of optimisation problems can be effectively captured and represented as symbolic knowledge. Incorporating human verification at different stages of the knowledge generation process can enhance the reliability of the generated knowledge. This helps ensure that the extracted textual and symbolic rules accurately reflect the requirements specified in the original problem description. However, a key challenge in incorporating human verification into the symbolic knowledge generation process is the need for specialised expertise. Verifying mathematical and symbolic representations typically requires knowledge of mathematics and modelling. To address this challenge, the proposed framework provides the flexibility to employ either human or LLM-based verification at different stages, allowing varying levels of human involvement. Our experimental results indicate that human verification of textual rules yields greater improvements in modelling accuracy than additional human verification of symbolic rules. This finding has important practical implications. Since textual rules are expressed in natural language, domain experts can verify them without requiring extensive knowledge of modelling. Consequently, combining human verification of textual rules with LLM-based verification of symbolic rules offers a practical balance between modelling accuracy, human effort, and the degree of automation. This approach reduces reliance on specialised optimisation expertise. At the same time, it retains the benefits of human involvement in improving the semantic correctness of mathematical models.

Modern LLMs exhibit strong code-generation capabilities, making the direct generation of solver-executable code from natural-language problem descriptions an attractive approach. However, directly generated code can be difficult to interpret and verify, particularly for users without programming or optimisation expertise. Therefore, ensuring both explainability and correctness remains a significant challenge. In contrast, mathematical models provide an explicit representation of decision variables, constraints, and objective functions, making the underlying optimisation logic more transparent. Nevertheless, generating an accurate intermediate mathematical model introduces an additional challenge, as modelling errors can propagate into the subsequent solver-executable code. Our experimental findings confirm that using unrefined mathematical models can result in lower code-generation accuracy than direct generation from problem descriptions. However, when these models are improved through the proposed neuro-symbolic verification and refinement process, they provide a more reliable intermediate representation for code generation. This enables more accurate generation of solver-executable code while preserving the interpretability offered by explicit mathematical models. 

Experiments conducted using different LLMs provide further evidence of the effectiveness of neuro-symbolic refinement in improving both rule satisfiability and objective-value-based accuracy. A strong positive correlation was also observed between these two evaluation metrics. As mathematical models become more semantically consistent through refinement, their corresponding solver-executable implementations also tend to achieve higher objective value-based accuracy. However, these improvements are accompanied by additional computational costs. Our cost analysis indicates that higher LLM expenditure is generally associated with improved rule satisfiability. However, increased expenditure does not necessarily lead to proportional improvements in rule satisfiability. Notably, some lower-cost refinement configurations achieve results comparable to those of more expensive alternatives. These findings highlight the importance of selecting appropriate LLMs for base model generation and subsequent refinement. Careful model selection can help achieve a favourable balance between modelling accuracy, refinement effectiveness, and LLM costs. 

\subsection{Why rule-based verification works}

A key contribution of the proposed approach is simplifying the verification of mathematical models through the use of problem-specific symbolic rules. Traditionally, manually verifying an entire mathematical model is challenging and requires substantial expertise in optimisation modelling. Even assessing whether an individual problem requirement has been correctly represented within a mathematical model can be non-trivial. To address this challenge, our approach reformulates semantic verification as a satisfiability problem. An important practical advantage of this rule-based verification approach is its independence from complete ground-truth solutions. Unlike existing evaluation methods that rely on reference mathematical models or known optimal objective values, the proposed approach can identify semantic modelling errors without requiring such information. This makes the approach particularly valuable for previously unseen real-world optimisation problems, where reference mathematical models and optimal objective values are often unavailable. Rather than assessing correctness solely through the final optimisation outcome, the framework examines whether individual semantic requirements are accurately represented in the mathematical model. Consequently, the proposed approach can detect semantic modelling errors that may remain undetected by objective-value-based evaluation. It also provides targeted diagnostic feedback by identifying the specific problem requirements violated by the mathematical model. This capability supports a more transparent and systematic assessment of mathematical model correctness, extending beyond the binary evaluation of whether a generated solution matches an expected outcome.

This distinction is particularly important given the stochastic nature of LLM generation. Pass@$k$ \citep{chen2021evaluating} is a commonly used evaluation metric that accounts for this variability by considering multiple candidate solutions. It measures the probability that at least one of the $k$ generated solutions is correct. However, applying Pass@$k$ requires a mechanism for determining which generated candidate is correct, which generally depends on reference solutions or ground-truth objective values. As discussed earlier, such reference information is often unavailable in practical settings. Consequently, generating $k$ candidate mathematical models alone does not provide a mechanism for determining which model should be selected. In contrast, rule-based verification provides diagnostic information for each individual generation by identifying which problem-specific requirements are satisfied or violated. Nevertheless, the effectiveness of rule-based verification depends on the coverage of the generated symbolic rules. Decomposing an optimisation problem into individual rules does not guarantee that every aspect of the original problem is captured. Consequently, satisfying all available rules should not be interpreted as a formal guarantee that the entire mathematical model is correct. However, for the semantics explicitly represented by the rule set, the proposed approach provides a precise and interpretable mechanism for detecting violations and generating actionable feedback. This highlights the value of rule-based neuro-symbolic verification as a complementary mechanism for enhancing the reliability and explainability of LLM-based modelling.

\subsection{Implications}

From a modelling perspective, neuro-symbolic verification has the potential to improve both the reliability and explainability of LLM-generated mathematical models. Symbolic verification not only detects violations of problem-specific requirements but also provides precise and targeted diagnostic feedback. Such targeted feedback can guide the LLM in correcting specific modelling errors. This avoids the need to regenerate or revise the entire mathematical model. More broadly, neuro-symbolic approaches have been explored as a means of enhancing the trustworthiness of LLMs in complex reasoning tasks \citep{rani2026neurosymbolic, gaur2024building}. These developments suggest that the principles demonstrated in this work may have broader applicability beyond modelling. In particular, the proposed rule-generation and verification framework has potential applications in other domains where LLMs are used to generate structured data or formal representations. As LLM-generated data becomes increasingly common, a fundamental challenge is how to verify the correctness and consistency of generated outputs at scale. Human verification can provide high-quality verification but becomes increasingly resource-intensive as the volume of generated data grows. Neuro-symbolic verification offers a potential mechanism for addressing this challenge. Domain-specific requirements can be represented as symbolic rules verified by either humans or LLMs. The generated outputs can then be transformed into machine-verifiable representations. Symbolic reasoning can subsequently be employed to automatically assess whether these outputs satisfy the specified requirements. This approach may be particularly applicable to scientific modelling and other structured domains. In these domains, variables, relationships, constraints, physical laws, and domain-specific requirements can often be represented formally and subjected to symbolic verification. However, the applicability of this approach depends on the extent to which the semantics of a domain can be represented through explicit symbolic rules. Domains with well-defined structures and relationships are therefore likely to be more amenable to this form of verification than highly subjective or weakly structured domains. These broader applications suggest that the proposed framework could serve as a foundation for integrating human knowledge, LLM-based generation, and symbolic reasoning. Such integration could support the systematic verification of AI-generated artefacts across domains beyond modelling.

\subsection{Limitations}

The proposed approach has several limitations. First, although human verification is incorporated into the rule-generation process, verifying symbolic rules can be challenging for a human without mathematical knowledge. Second, the current verification process primarily determines whether the generated mathematical model satisfies the specified symbolic rules. It does not explicitly detect irrelevant or redundant decision variables and constraints. Consequently, an LLM-generated mathematical model may satisfy all available rules while still containing unnecessary modelling components. This limitation also highlights the dependence of the proposed approach on the coverage of the generated rules. Aspects of the optimisation problem that are not captured by these rules cannot be directly assessed through the current verification process. A further limitation arises from differences in the logical strength of symbolic representations. As illustrated in Figure \ref{fig:fig_6}, the problem description contains the semantic requirement ``three times as many.'' However, this requirement is represented differently in the symbolic rule and the base mathematical model, using $\geq$ and $=$, respectively. Under the proposed implication-based satisfiability check, the equality constraint is logically stronger than the corresponding inequality. Therefore, any assignment satisfying the equality also satisfies the inequality, preventing the satisfiability solver from producing a counterexample that exposes the discrepancy. Nevertheless, the two constraints define different feasible regions and may consequently produce different optimal objective values. This example highlights an inherent limitation of one-directional implication-based verification. Although demonstrating that a mathematical model satisfies a symbolic rule establishes consistency with that rule, semantic equivalence between the mathematical model and the intended requirement cannot be guaranteed in all cases.

\begin{figure*}[!t]
\centering

\begin{tikzpicture}[
    font=\sffamily
]

% =========================================================
% COLUMN 1: Problem Description
% =========================================================

\node[
    anchor=north,
    font=\bfseries\normalsize
] at (2.2,0)
{Problem Description};

\node[
    anchor=north,
    text width=4.15cm,
    align=justify,
    font=\small
] at (2.2,-1.25)
{
A parent feeds their baby apple- and carrot-flavoured baby food.
Each apple serving provides 2 units of fat and 5 units of folate,
while each carrot serving provides 4 units of fat and 3 units of
folate. The baby must eat \hl{three times as many apple servings
as carrot servings} and at least 2 carrot servings. Given a maximum
of 100 units of folate, determine the number of servings of each
flavour that maximise fat intake.
};

% =========================================================
% COLUMN 2: Base Mathematical Model
% =========================================================

\node[
    anchor=north,
    font=\bfseries\normalsize
] at (6.55,0)
{Base Mathematical Model};

\node[
    anchor=north west,
    text width=3.65cm,
    align=left,
    inner sep=0pt,
    font=\ttfamily\scriptsize
] at (4.85,-0.60)
{
\{\\[2pt]
\hspace{0.15cm}variables: \{\\
\hspace{0.35cm}x: \{type: int, lb: 0\},\\
\hspace{0.35cm}y: \{type: int, lb: 0\}\\
\hspace{0.15cm}\},\\[7pt]

\hspace{0.15cm}constraints: [\\
\hspace{0.35cm}y >= 2,\\
\hspace{0.35cm}\hl{x == 3*y},\\
\hspace{0.35cm}5*x + 3*y <= 100\\
\hspace{0.15cm}],\\[7pt]

\hspace{0.15cm}objective: \{\\
\hspace{0.35cm}sense: max,\\
\hspace{0.35cm}expr: 2*x + 4*y\\
\hspace{0.15cm}\}\\
\}
};

% Objective value directly under Column 2
\node[
    anchor=north,
    text width=3.8cm,
    align=center,
    font=\bfseries\small
] at (6.55,-6.30)
{
Optimal Objective Value:\\
50.0
};

% =========================================================
% COLUMN 3: Symbolic Verification
% =========================================================

\node[
    anchor=north,
    font=\bfseries\small
] at (10.45,-0.75)
{Symbolic Rule:};

\node[
    anchor=north,
    font=\normalsize
] at (10.45,-1.40)
{
$x \geq 3y$
};

\node[
    anchor=north,
    font=\bfseries\small
] at (10.45,-4.15)
{Counterexample:};

\node[
    anchor=north,
    font=\small
] at (10.45,-4.75)
{None};

% =========================================================
% COLUMN 4: Correct Mathematical Model
% =========================================================

\node[
    anchor=north,
    font=\bfseries\normalsize
] at (14.35,0)
{Correct Mathematical Model};

\node[
    anchor=north west,
    text width=3.65cm,
    align=left,
    inner sep=0pt,
    font=\ttfamily\scriptsize
] at (12.65,-0.60)
{
\{\\[2pt]
\hspace{0.15cm}variables: \{\\
\hspace{0.35cm}x: \{type: int, lb: 0\},\\
\hspace{0.35cm}y: \{type: int, lb: 0\}\\
\hspace{0.15cm}\},\\[7pt]

\hspace{0.15cm}constraints: [\\
\hspace{0.35cm}y >= 2,\\
\hspace{0.35cm}\hl{x >= 3*y},\\
\hspace{0.35cm}5*x + 3*y <= 100\\
\hspace{0.15cm}],\\[7pt]

\hspace{0.15cm}objective: \{\\
\hspace{0.35cm}sense: max,\\
\hspace{0.35cm}expr: 2*x + 4*y\\
\hspace{0.15cm}\}\\
\}
};

% Objective value directly under Column 4
\node[
    anchor=north,
    text width=3.8cm,
    align=center,
    font=\bfseries\small
] at (14.35,-6.30)
{
Optimal Objective Value:\\
54.0
};

\end{tikzpicture}

\caption{Example illustrating a limitation of the proposed symbolic verification approach. The base mathematical model represents the relationship between the decision variables as $x=3y$, whereas the symbolic rule specifies $x \geq 3y$. The satisfiability-based verification fails to distinguish these mathematical models in this case, despite the two symbolic representations producing different optimal objective values.}
\label{fig:fig_6}
\end{figure*}

\subsection{Future work}

Future work can extend the proposed approach in several directions. The reasoning effort of all evaluated LLMs was configured at a low level in the current experiments. Future work could systematically investigate different reasoning effort levels to determine their impact. Second, the proposed framework could be evaluated using additional optimisation datasets encompassing a wider range of problem types, structures, and levels of complexity. Such evaluations would provide further insights into the generalisability of the framework across diverse optimisation problems. Third, future work could investigate bidirectional symbolic equivalence checking using satisfiability solvers. Rather than verifying only whether the mathematical model implies the symbolic rules, bidirectional verification could assess logical equivalence between the mathematical model and the corresponding symbolic requirements. This could help identify overly restrictive mathematical models that remain undetected by the current one-directional verification approach. The verification framework could also be extended to identify and eliminate irrelevant or redundant variables and constraints. Such an extension could improve not only the semantic correctness of mathematical models but also their structural simplicity and conciseness. Finally, the proposed neuro-symbolic verification framework could be extended beyond modelling to other structured domains. In such domains, relevant requirements could be explicitly represented as symbolic knowledge and leveraged to systematically verify LLM-generated outputs.

\section{Methods}

\subsection{Rule generation}

For each optimisation problem, we generate a set of problem-specific rules that capture the essential components of its mathematical model. As illustrated in Figure \ref{fig:fig_3}, the rule generation process consists of two stages: textual rule generation and symbolic rule generation. In the first stage, an LLM is prompted to generate a set of human-readable rules expressed in simple, concise natural language. These rules are subsequently reviewed by either a human expert or an LLM to assess their correctness and completeness with respect to the original problem description. Once verified, the textual rules are converted into symbolic rules using an LLM. During this conversion, both the verified textual rules and the base mathematical model are provided as inputs. The base mathematical model serves as a reference for variable definitions, notation, and mathematical expressions. This ensures that the generated symbolic rules are aligned with the mathematical representation of the base model. This consistency is essential, as the symbolic rules are subsequently compared directly against the base mathematical model during the symbolic verification stage. Finally, the generated symbolic rules undergo an additional verification step performed by either a human expert or an LLM. This step aims to ensure that the symbolic rules accurately represent the corresponding textual rules while preserving the semantic requirements of the original optimisation problem.

Rules are generated for the three core components of a mathematical model: decision variables, constraints, and the objective function. The prompt explicitly specifies the type of rule to be generated (i.e., variable, constraint, or objective). We first generate variable rules because decision variables provide the foundation for defining both the constraints and the objective function. These rules specify the decision variables required to represent the problem, including their types (e.g., continuous, integer, or binary) and valid bounds. Once the decision variables have been defined, constraint rules are generated to capture the key requirements and relationships that must hold for a feasible solution. Finally, objective rules are generated to capture the optimisation goal. These rules specify the optimisation sense (minimisation or maximisation) and the mathematical expression defining the objective function. This process produces a set of symbolic rules that consistently capture the essential components of the optimisation problem and can subsequently be used for automated neuro-symbolic verification.

\subsection{Neuro symbolic verification}

As illustrated in Figure \ref{fig:fig_3}, the neuro-symbolic verification process requires two key inputs: the base mathematical model and the rule set. The base mathematical model serves as the artefact that is both verified and iteratively refined throughout our framework. To generate this model, we provide the problem description to the LLM and prompt it to produce a complete mathematical model for the optimisation problem. The generated mathematical model is represented in a structured format, which is essential for subsequent symbolic verification and automated refinement. This structured representation can be viewed as the LLM's initial interpretation of the problem, comprising the decision variables, constraints, and objective function required to solve it. 

For neuro-symbolic verification, we provide the LLM-generated base mathematical model and a symbolic rule related to the problem to a satisfiability (SMT) solver. As shown in Figure \ref{fig:model_to_rules}, the solver checks whether the base mathematical model logically implies the symbolic rule. More specifically, it searches for a variable assignment that satisfies the base mathematical model while violating the symbolic rule. If such an assignment exists, the implication does not hold, and the solver returns the assignment as a counterexample. This counterexample identifies a specific scenario in which the generated mathematical model fails to satisfy the required rule and is subsequently used to refine the model. This verification process is performed independently for every symbolic rule. Consequently, for each rule that is not implied by the base mathematical model, the SMT solver produces a corresponding counterexample that guides the refinement process.

\begin{figure}[t]
    \centering
    Base mathematical model $\Rightarrow$ Symbolic rule
    \caption{The logical condition determines whether the base mathematical model implies the symbolic rule. Specifically, it checks whether there exists a variable assignment that satisfies the mathematical model while violating the symbolic rule.}
    \label{fig:model_to_rules}
\end{figure}

\subsection{Model Refinement}

As illustrated in Figure \ref{fig:fig_3}, the model refinement stage takes the original problem description and the LLM-generated base mathematical model as inputs. It also receives the symbolic rules that failed verification and their corresponding counterexamples generated by the SMT solver. Using this information, the LLM revises the mathematical model to address the identified violations while preserving the correct components of the existing mathematical model. To systematically refine the mathematical model, we adopt an iterative verification–refinement workflow organised into three rule types: variable rules, constraint rules, and objective rules. For each rule type, the current mathematical model is verified. If no violations are detected, the workflow proceeds to the next rule type. Otherwise, the LLM refines the model using the identified violations and their associated counterexamples. This process is repeated for each rule type until all violations are resolved or the predefined maximum number of refinement attempts is reached. Once either condition is met, the workflow proceeds to the next rule type, even if some violations remain unresolved. After all three rule types have been completed, the resulting mathematical model is returned as the final refined model. The order of refinement is motivated by the structural dependencies among the components of a mathematical model. Decision variables form the foundation for defining constraints and the objective function. Therefore, refining variable definitions first helps prevent errors from propagating to subsequent stages. Similarly, addressing constraint violations before refining the objective function allows issues affecting the feasible region to be resolved before considering the optimisation objective. This sequential approach enables targeted refinement of individual model components while minimising the risk of introducing inconsistencies into previously verified components.

\subsection{Experimental setup}

For our experiments, we used two widely adopted modelling benchmarks: IndustryOR \citep{huang2025orlm} and LPWP \citep{ramamonjison2022augmenting}. Specifically, we used refined versions of these datasets, comprising 55 problems from IndustryOR and 62 problems from LPWP. To evaluate the effectiveness of the proposed approach across LLMs with varying capabilities, we selected five models: GPT-5 Nano, GPT-5 \citep{openai2025gpt5}, GPT-5.5 \citep{openai2026gpt55}, Claude Sonnet 4.6 \citep{anthropic2026claudesonnet46}, and Claude Opus 4.8 \citep{anthropic2026claudeopus48}. Each LLM was used to generate base mathematical models from the corresponding problem descriptions. The prompt used for base mathematical model generation is provided in Appendix \ref{base_mathematical_model}. ChatGPT \citep{openai2026chatgpt} was subsequently used for the rule generation process. The prompt used for textual rule generation is provided in Appendix \ref{human_readable_rule}. In experiments involving human verification of textual rules, the authors served as human verifiers. For experiments involving LLM-based verification of textual rules, the prompt provided in Appendix \ref{textual_rule_verification} was employed. Similarly, the prompt used for symbolic rule generation is presented in Appendix \ref{symbolic_rule_generation}. In experiments involving human verification of symbolic rules, the authors served as human verifiers. For experiments involving LLM-based verification of symbolic rules, the prompt provided in Appendix \ref{symbolic_rule_verification} was employed. For neuro-symbolic verification, we employed the Microsoft Z3 satisfiability modulo theories (SMT) solver \citep{demoura2008z3}. Both the generated mathematical models and the symbolic rules were automatically translated into Z3 expressions using Python. Rather than directly proving the implication in Figure \ref{fig:model_to_rules}, we verified its negation (Appendix \ref{imply}). Specifically, Z3 searched for a variable assignment that satisfies the negation of the implication. If such an assignment exists, it represents a counterexample that satisfies the constraints of the generated mathematical model while violating the symbolic rule. This indicates that the mathematical model does not logically imply the symbolic rule. This mechanism naturally enables Z3 to produce counterexamples, which are subsequently used to guide the refinement process. We employed GPT-5 Nano, GPT-5, GPT-5.5, Claude Sonnet 4.6, and Claude Opus 4.8 for the model refinement process. Three specialised prompts were used to address errors in variable definitions, constraints, and objective functions, respectively (Appendices \ref{variable}, \ref{constraint}, and \ref{objective}).

To evaluate the proposed approach against existing methods, we implemented four baseline approaches: Self-Refine, ORMind, Autoformulation, and OptiMUS. Although these methods do not explicitly employ neuro-symbolic techniques, they were selected for incorporating iterative feedback mechanisms to improve the generated outputs. Self-Refine is a general-purpose refinement framework not designed for modelling, whereas ORMind, Autoformulation, and OptiMUS are specifically developed for automated modelling. The original implementations of ORMind, Autoformulation, and OptiMUS generate solver-executable code directly from problem descriptions. However, to enable a consistent comparison with the proposed approach, we adapted these methods to generate and refine mathematical models rather than solver-executable code. Similarly, Self-Refine was implemented to operate on mathematical models. For all approaches except OptiMUS, both the problem description and an initial mathematical model were provided as inputs. This experimental setup aligns with the proposed approach, which focuses on refining an initially generated mathematical model. It therefore enables a fair comparison of the model refinement capabilities of the different methods. In contrast, OptiMUS was provided only with the problem description, as identifying modelling parameters and constructing the initial formulation are integral components of its methodology. Each approach employs multiple iterations to improve the generated mathematical model. To ensure a fair comparison in terms of computational cost, we adjusted the maximum number of refinement iterations for each method to maintain LLM token costs within a comparable range. Furthermore, GPT-5 Nano was used as the underlying LLM across all approaches.

 To convert the generated mathematical models into solver-executable Python code, we employed the standard  modelling prompt provided in Appendix \ref{standard}. This prompt has been adopted as a baseline in previous studies on LLM-based modelling \citep{xiao2024chainofexperts}. To ensure consistency across all experiments, GPT-5 Nano was used exclusively for generating the solver-executable code. For all LLMs, the maximum output token limit was set to $7{,}000$. For GPT-5 Nano, GPT-5, and GPT-5.5, the reasoning effort was set to \textit{low}. For Claude Sonnet 4.6 and Claude Opus 4.8, the reasoning effort was also set to \textit{low}, with the thinking style configured as \textit{adaptive}. To evaluate the LLM cost associated with the proposed approach, we calculated the cost incurred during both base mathematical model generation and model refinement. The cost was computed using the number of input and output tokens consumed at each stage and the corresponding input and output token prices of each LLM. The token pricing used for each model is provided in Appendix \ref{pricing}.

We evaluated the generated mathematical models using two complementary criteria: rule satisfiability and expert verification, with the latter conducted by the authors. Additionally, for selected experiments, the mathematical models were converted into solver-executable code and solved using the Gurobi Optimiser \citep{gurobi}. The generated code was evaluated using two approaches: expert verification and objective value-based verification. Expert verification was conducted by the authors to assess the correctness of the generated code. Objective value-based verification involved comparing the optimal objective value obtained by executing the generated code with the corresponding ground-truth optimal objective value provided in the benchmark dataset. The implementation code and datasets used in the experiments are publicly available at \url{https://github.com/pivithuruthejanamarasinghe/neuro-symbolic-refinement/tree/main}

\section{Acknowledgements}

This research was supported by the RMIT Advanced Computing Ecosystem (RACE) through the RACE Merit Allocation Scheme (RMAS), which provided cloud computing resources for the project.

\section{Author Contributions}

All authors contributed to this research. P.T.A. designed the methodology, led the development of the framework, conducted all experiments, and wrote the manuscript. Authors S.N., Y.S., and D.A. provided supervision throughout the research and critically reviewed the research artefacts and manuscript drafts.

\section{Competing Interests}

The authors declare no competing interests.

% \bibliographystyle{unsrtnat}
% \bibliography{Machine_Intelligence/references}

\clearpage
\appendix

\section{Prompts}

\subsection{Base mathematical model generation}
\label{base_mathematical_model}

\begin{tcolorbox}[
title={},
colback=gray!5!white,
colframe=gray!50!black,
fonttitle=\bfseries,
fontupper=\footnotesize,
enhanced,
breakable,
parskip=6pt
]

You are an expert in operations research and optimisation modelling.

You are given an optimisation problem description.

Extract the mathematical optimisation model and return it strictly as a Python dictionary.

\textbf{Output format:}

\begin{verbatim}
{
    "variables": {
        "x": {"type": "", "lb": 0},
        "y": {"type": "", "lb": 0}
    },

    "constraints": [
        "x <= 100",
        "y <= 170",
        "x + y <= 140"
    ],

    "objective": {
        "sense": "min",
        "expr": "50*x + 20*y"
    }
}
\end{verbatim}

\textbf{Rules}

\textbf{Variable naming:}

1. If there is 1 decision variable, use \texttt{x}.

2. If there are 2 decision variables, use \texttt{x}, \texttt{y}.

3. If there are 3 decision variables, use \texttt{x}, \texttt{y}, \texttt{z}.

4. If there are more than 3 decision variables, use
\texttt{x\_1}, \texttt{x\_2}, \ldots, \texttt{x\_n}.

5. Use the same variable names everywhere.

\textbf{Variable rules:}

6. Use type \texttt{"int"} for count or discrete variables
(products, workers, machines, people, batches, trips, pills, etc.).

7. Use type \texttt{"real"} for continuous variables
(time, area, volume, weight, money, proportions, etc.).

8. Include \texttt{"lb"} only when explicitly stated or directly implied.

9. Include \texttt{"ub"} only when explicitly stated.

10. Variables must appear in natural order.

\textbf{Constraint rules:}

11. Constraints must be strings.

12. Use only \texttt{<=}, \texttt{>=}, and \texttt{==} operators.

13. Convert strict inequalities as follows:

\begin{verbatim}
x > y  ->  x >= y
x < y  ->  x <= y
\end{verbatim}

14. Convert percentage-based relationships into linear inequalities. For example:

\begin{verbatim}
"at least 40%"  -> linear inequality
"at most twice" -> linear inequality
\end{verbatim}

15. Expand constraints fully using the defined variable names.

\textbf{Objective rules:}

16. Objective sense must be \texttt{"min"} or \texttt{"max"}.

17. The objective expression must be a string.

18. Use only linear expressions unless the problem explicitly defines nonlinear relationships.

19. If no objective exists, use:

\begin{verbatim}
{
    "sense": "none",
    "expr": "not_applicable"
}
\end{verbatim}

\textbf{Output rules:}

20. Return only a valid Python dictionary.

21. Do not include explanations.

22. Do not include Markdown.

23. Do not include comments.

24. Do not include code fences.

\textbf{Example:}

\begin{verbatim}
{
    "variables": {
        "x": {"type": "int", "lb": 0},
        "y": {"type": "int", "lb": 0}
    },

    "constraints": [
        "5*x <= 2500",
        "7*y <= 3300",
        "y >= x",
        "3*x >= 2*y"
    ],

    "objective": {
        "sense": "min",
        "expr": "4*x + 6*y"
    }
}
\end{verbatim}

\textbf{Problem:}

\{problem\}

\end{tcolorbox}

\subsection{Textual rule generation}
\label{human_readable_rule}

\begin{tcolorbox}[
title={},
colback=gray!5!white,
colframe=gray!50!black,
fonttitle=\bfseries,
fontupper=\footnotesize,
enhanced,
breakable,
parskip=6pt
]

You are an expert in operations research and optimisation modelling.

You are given an optimisation problem description.

Generate a list of simple human-readable rules that capture the information required to correctly formulate the optimisation problem.

\textbf{Rules:}

1. Each rule must describe one requirement from the problem.

2. Keep each rule simple, clear, and concise.

3. Preserve all important numerical values, limits, coefficients, and relationships stated in the problem.

4. Include rules describing decision quantities, restrictions, resource limits, and the optimisation objective when applicable.

5. Do not introduce information that is not stated or directly implied by the problem.

6. Do not generate mathematical equations or solver code.

7. Do not solve the optimisation problem.

8. Return only a list of rules.

\textbf{Output format:}

\begin{verbatim}
[
    "Rule 1",
    "Rule 2",
    "Rule 3"
]
\end{verbatim}

\textbf{Problem:}

\{problem\}

\end{tcolorbox}

\subsection{Textual rule verification}
\label{textual_rule_verification}

\begin{tcolorbox}[
title={},
colback=gray!5!white,
colframe=gray!50!black,
fonttitle=\bfseries,
fontupper=\footnotesize,
enhanced,
breakable,
parskip=6pt
]

You are an expert in operations research and optimisation modelling.

You are given an optimisation problem description and a list of human-readable rules extracted from it.

Evaluate whether the rules accurately and completely represent the original optimisation problem.

\textbf{Instructions:}

1. Verify each rule against the original problem description and identify any incorrect, misleading, contradictory, or unsupported rules.

2. Determine whether the rules collectively capture all essential information required to formulate the optimisation problem correctly.

3. Identify any missing rules related to decision variables, constraints, numerical values, resource limits, relationships, or the optimisation objective.

4. Identify any ambiguities or assumptions that could affect the mathematical formulation.

5. Do not introduce additional requirements or restrictions that are not stated or directly implied by the problem.

6. Evaluate the semantic correctness of each rule rather than its wording or mathematical representation.

7. Do not mark a rule as incorrect simply because it can be expressed differently.

8. Do not generate mathematical equations or solver code.

9. Do not solve the optimisation problem.

10. Provide a corrected and complete list of rules only if the original rules contain errors or omissions.

\textbf{Output format:}

Return the following information:

\begin{verbatim}
{
    "correct": true,
    "complete": true,
    "incorrect_rules": [],
    "missing_rules": [],
    "corrected_rules": []
}
\end{verbatim}

If the original rules are incorrect or incomplete, set the corresponding fields to false and provide the incorrect rules, missing rules, and a complete corrected rule list.

\textbf{Problem:}

\{problem\}

\textbf{Human-Readable Rules:}

\{rules\}

\end{tcolorbox}

\subsection{Symbolic rule generation}
\label{symbolic_rule_generation}

\begin{tcolorbox}[
title={},
colback=gray!5!white,
colframe=gray!50!black,
fonttitle=\bfseries,
fontupper=\footnotesize,
enhanced,
breakable,
parskip=6pt
]

You are an expert in operations research, mathematical modelling, and symbolic reasoning.

You are given:

1. A set of human-verified rules.

2. A base mathematical model.

Convert the human-verified rules into symbolic rules using the variables defined in the base mathematical model.

\textbf{Rules:}

1. Use only the variables defined in the base mathematical model.

2. Use the same variable names as the base mathematical model.

3. Preserve the meaning of the human-verified rules exactly.

4. Preserve all numerical values, coefficients, bounds, and relationships in the human-verified rules.

5. Use the base mathematical model only to understand the variables and their meanings.

6. Do not correct, modify, or copy incorrect relationships from the base mathematical model.

7. Do not introduce information that is not contained in the human-verified rules.

8. Express all symbolic constraints as strings.

9. Use only \texttt{<=}, \texttt{>=}, and \texttt{==} for constraint relationships.

10. Return only a valid Python dictionary.

\textbf{Output format:}

\begin{verbatim}
{
    "variables": {
        "x_1": {"type": "real", "lb": 0},
        "x_2": {"type": "int", "lb": 0}
    },

    "constraints": [
        "2*x_1 + 3*x_2 <= 100",
        "x_1 >= 2*x_2"
    ],

    "objective": {
        "sense": "max",
        "expr": "5*x_1 + 4*x_2"
    }
}
\end{verbatim}

\textbf{Human-verified rules:}

\{rules\}

\textbf{Base mathematical model:}

\{base\_mathematical\_model\}

\end{tcolorbox}

\subsection{Symbolic rule verification}
\label{symbolic_rule_verification}

\begin{tcolorbox}[
title={},
colback=gray!5!white,
colframe=gray!50!black,
fonttitle=\bfseries,
fontupper=\footnotesize,
enhanced,
breakable,
parskip=6pt
]

You are an expert in operations research and optimisation modelling.

You are given an optimisation problem description and a mathematical optimisation model represented in JSON.

Evaluate whether the mathematical model accurately and completely represents the original optimisation problem.

\textbf{Instructions:}

1. Verify that all decision variables correctly represent the quantities or decisions described in the problem, including their types and bounds.

2. Verify each constraint against the original problem description, including numerical values, coefficients, inequality directions, logical relationships, and resource limitations.

3. Determine whether the constraints collectively capture all essential requirements of the original problem.

4. Verify that the objective function correctly represents the optimisation direction and all relevant costs, profits, or other quantities.

5. Identify any incorrect, missing, contradictory, overly restrictive, or unsupported variables, constraints, or objective components.

6. Identify any assumptions or ambiguities that could affect the correctness of the mathematical formulation.

7. Distinguish between aggregate resource capacity and individual resource limitations, particularly in scheduling, assignment, and sequencing problems.

8. Evaluate semantic correctness rather than mathematical notation or formulation style.

9. Do not mark mathematically equivalent formulations, redundant variables, or redundant constraints as incorrect unless they change the feasible region or objective.

10. Do not assume that a mathematical model is correct simply because it produces a feasible or optimal solution.

11. Do not introduce additional requirements or restrictions that are not stated or directly implied by the problem.

12. Do not solve the optimisation problem or calculate the optimal solution.

13. Provide a corrected mathematical model only if the original model contains errors or omissions.

14. Return only the specified JSON output.

\textbf{Output format:}

\begin{verbatim}
{
    "correct": true,
    "complete": true,
    "incorrect_variables": [],
    "incorrect_constraints": [],
    "incorrect_objective": [],
    "missing_constraints": [],
    "unsupported_assumptions": [],
    "explanation": "",
    "corrected_model": null
}
\end{verbatim}

Set \texttt{correct} to \texttt{false} if any variable, constraint, or objective component is semantically incorrect.

Set \texttt{complete} to \texttt{false} if any essential requirement from the original problem is missing.

If the problem description is ambiguous, identify the ambiguity without treating a reasonable interpretation as definitively incorrect.

Provide concise explanations for identified issues.

Set \texttt{corrected\_model} to \texttt{null} when no corrections are necessary. Otherwise, provide the complete corrected mathematical model in the same JSON structure as the original.

\textbf{Problem Description:}

\{problem\}

\textbf{Mathematical Model:}

\{model\}

\end{tcolorbox}

\subsection{Variable-level model repair}
\label{variable}

\begin{tcolorbox}[
title={},
colback=gray!5!white,
colframe=gray!50!black,
fonttitle=\bfseries,
fontupper=\footnotesize,
enhanced,
breakable,
parskip=6pt
]

You are an expert in operations research and optimisation modelling.

You are given:

1. The original optimisation problem description.

2. A generated mathematical model.

3. Variable issues found by a symbolic checker.

Your task is to repair the generated mathematical model so that it satisfies the variable issues and correctly represents the original problem.

Return it strictly as a Python dictionary.

\textbf{Output format:}

\begin{verbatim}
{
    "variables": {
        "x": {"type": "", "lb": 0},
        "y": {"type": "", "lb": 0}
    },

    "constraints": [
        "x <= 100",
        "y <= 170",
        "x + y <= 140"
    ],

    "objective": {
        "sense": "min",
        "expr": "50*x + 20*y"
    }
}
\end{verbatim}

\textbf{Rules}

\textbf{Variable issue handling:}

4. If variable issues include \texttt{missing\_variables}, add the missing variables.

5. If variable issues include \texttt{variable\_type\_mismatch}, change the variable type.

6. If variable issues include \texttt{boundary\_issues}, use the counterexample and rule to infer the missing or incorrect bound.

7. If the counterexample shows \texttt{x = 0} but the rule requires \texttt{x >= 100}, add or correct \texttt{"lb": 100} for \texttt{x}.

8. If the counterexample shows \texttt{x = 151} but the rule requires \texttt{x <= 150}, add or correct \texttt{"ub": 150} for \texttt{x}.

9. If the rule contains stronger bounds than the generated model, update the variable definitions accordingly.

10. Do not remove valid objective or problem constraints while fixing variable issues.

\textbf{Output rules:}

11. Return only a valid Python dictionary.

12. Do not include explanations.

13. Do not include Markdown.

14. Do not include comments.

15. Do not include code fences.

16. Use only \texttt{<=}, \texttt{>=}, and \texttt{==} operators.

17. Objective sense must be \texttt{"min"} or \texttt{"max"}.

18. Use type \texttt{"int"} for count or discrete variables
(products, workers, machines, people, batches, trips, pills, etc.).

19. Use type \texttt{"real"} for continuous variables
(time, area, volume, weight, money, proportions, etc.).

\textbf{Example:}

\begin{verbatim}
{
    "variables": {
        "x": {"type": "int", "lb": 0},
        "y": {"type": "int", "lb": 0}
    },

    "constraints": [
        "5*x <= 2500",
        "7*y <= 3300",
        "y >= x",
        "3*x >= 2*y"
    ],

    "objective": {
        "sense": "min",
        "expr": "4*x + 6*y"
    }
}
\end{verbatim}

\textbf{Original problem:}

\{problem\}

\textbf{Generated mathematical model:}

\{mathematical\_model\}

\textbf{Variable issues:}

\{issues\}

\textbf{Corrected mathematical model:}

\end{tcolorbox}

\subsection{Constraint-level model repair}
\label{constraint}

\begin{tcolorbox}[
title={},
colback=gray!5!white,
colframe=gray!50!black,
fonttitle=\bfseries,
fontupper=\footnotesize,
enhanced,
breakable,
parskip=6pt
]

You are an expert in operations research and optimisation modelling.

You are given:

1. The original optimisation problem description.

2. A generated mathematical model.

3. Constraint issues found by a symbolic checker.

Your task is to repair the generated mathematical model so that it satisfies the constraint issues and correctly represents the original problem.

Return it strictly as a Python dictionary.

\textbf{Output format:}

\begin{verbatim}
{
    "variables": {
        "x": {"type": "", "lb": 0},
        "y": {"type": "", "lb": 0}
    },

    "constraints": [
        "x <= 100",
        "y <= 170",
        "x + y <= 140"
    ],

    "objective": {
        "sense": "min",
        "expr": "50*x + 20*y"
    }
}
\end{verbatim}

\textbf{Rules}

\textbf{Constraint issue handling:}

4. If constraint issues are available, use the provided
\texttt{counterexample}, \texttt{mathematical\_model}, and \texttt{rule}
to identify why the generated mathematical model violates the required constraint.

5. The \texttt{counterexample} is a variable assignment that satisfies the
current \texttt{mathematical\_model} but violates the required \texttt{rule}.
Modify the generated mathematical model so that this counterexample is no longer feasible.

\textbf{Output rules:}

6. Return only a valid Python dictionary.

7. Do not include explanations.

8. Do not include Markdown.

9. Do not include comments.

10. Do not include code fences.

11. Use only \texttt{<=}, \texttt{>=}, and \texttt{==} operators.

12. Objective sense must be \texttt{"min"} or \texttt{"max"}.

13. Use type \texttt{"int"} for count or discrete variables
(products, workers, machines, people, batches, trips, pills, etc.).

14. Use type \texttt{"real"} for continuous variables
(time, area, volume, weight, money, proportions, etc.).

\textbf{Example:}

\begin{verbatim}
{
    "variables": {
        "x": {"type": "int", "lb": 0},
        "y": {"type": "int", "lb": 0}
    },

    "constraints": [
        "5*x <= 2500",
        "7*y <= 3300",
        "y >= x",
        "3*x >= 2*y"
    ],

    "objective": {
        "sense": "min",
        "expr": "4*x + 6*y"
    }
}
\end{verbatim}

\textbf{Original problem:}

\{problem\}

\textbf{Generated mathematical model:}

\{mathematical\_model\}

\textbf{Constraint issues:}

\{issues\}

\textbf{Corrected mathematical model:}

\end{tcolorbox}

\subsection{Objective-level model repair}
\label{objective}

\begin{tcolorbox}[
title={},
colback=gray!5!white,
colframe=gray!50!black,
fonttitle=\bfseries,
fontupper=\footnotesize,
enhanced,
breakable,
parskip=6pt
]

You are an expert in operations research and optimisation modelling.

You are given:

1. The original optimisation problem description.

2. A generated mathematical model.

3. Objective issues found by a symbolic checker.

Your task is to repair only the objective function of the generated mathematical model so that it correctly represents the original optimisation problem.

Return it strictly as a Python dictionary.

\textbf{Output format:}

\begin{verbatim}
{
    "variables": {
        "x": {"type": "", "lb": 0},
        "y": {"type": "", "lb": 0}
    },

    "constraints": [
        "x <= 100",
        "y <= 170",
        "x + y <= 140"
    ],

    "objective": {
        "sense": "min",
        "expr": "50*x + 20*y"
    }
}
\end{verbatim}

\textbf{Rules}

\textbf{Objective issue handling:}

4. If objective issues include \texttt{sense\_mismatch}, update the objective
sense to match the rule.

5. If objective issues include \texttt{objective\_mismatch}, use the rule to
update the objective function.

\textbf{Output rules:}

6. Return only a valid Python dictionary.

7. Do not include explanations.

8. Do not include Markdown.

9. Do not include comments.

10. Do not include code fences.

11. Use only \texttt{<=}, \texttt{>=}, and \texttt{==} operators.

12. Objective sense must be \texttt{"min"} or \texttt{"max"}.

13. Use type \texttt{"int"} for count or discrete variables
(products, workers, machines, people, batches, trips, pills, etc.).

14. Use type \texttt{"real"} for continuous variables
(time, area, volume, weight, money, proportions, etc.).

\textbf{Example:}

\begin{verbatim}
{
    "variables": {
        "x": {"type": "int", "lb": 0},
        "y": {"type": "int", "lb": 0}
    },

    "constraints": [
        "5*x <= 2500",
        "7*y <= 3300",
        "y >= x",
        "3*x >= 2*y"
    ],

    "objective": {
        "sense": "min",
        "expr": "4*x + 6*y"
    }
}
\end{verbatim}

\textbf{Original problem:}

\{problem\}

\textbf{Generated mathematical model:}

\{mathematical\_model\}

\textbf{Objective issues:}

\{issues\}

\textbf{Corrected mathematical model:}

\end{tcolorbox}

\subsection{Standard prompt}
\label{standard}

\begin{tcolorbox}[
title={},
colback=gray!5!white,
colframe=gray!50!black,
fonttitle=\bfseries,
fontupper=\footnotesize,
enhanced,
breakable,
parskip=6pt
]

You are a Python programmer in the field of operations research and optimisation. Your proficiency in utilising third-party libraries such as Gurobi is essential. In addition to your expertise in Gurobi, familiarity with related libraries and tools, such as NumPy, is also desirable.

You are given a specific optimisation problem. Your task is to develop an efficient Python program using Gurobi that correctly solves the given problem.

\textbf{Original problem:}

\{problem\}

\textbf{Mathematical model:}

\{mathematical\_model\}

Generate the Python code directly and strictly adhere to Gurobi syntax.

The objective value must be rounded to two decimal places.

Return \texttt{"infeasible"} if the problem is infeasible and \texttt{"unbounded"} if the problem is unbounded.

\textbf{Example starter code:}

\begin{verbatim}
def solution():
    # To be implemented

    if model.Status == GRB.OPTIMAL:
        return round(model.ObjVal, 2)
    elif model.Status == GRB.INFEASIBLE or model.Status == GRB.INF_OR_UNBD:
        return "infeasible"
    elif model.Status == GRB.UNBOUNDED:
        return "unbounded"
\end{verbatim}

\end{tcolorbox}

\section{Z3}

\subsection{Mathematical model verification}
\label{imply}

\begin{tcolorbox}[
title={},
colback=gray!5!white,
colframe=gray!50!black,
fonttitle=\bfseries,
fontupper=\footnotesize,
enhanced,
breakable,
parskip=6pt
]

\begin{verbatim}
solver.add(Not(Implies(mathematical_model, rule)))

status = solver.check()

if status == sat:
    counter_example = solver.model()
\end{verbatim}

\end{tcolorbox}

\section{Cost calculation}

\subsection{Input and output token pricing}
\label{pricing}

\begin{table}[!htbp]
\centering
\caption{Input and output token pricing of the LLMs used in the experiments. Prices are reported in USD per one million tokens.}
\label{tab:llm_pricing}
\begin{tabular}{lcc}
\hline
\textbf{Model} &
\textbf{Input (USD/1M tokens)} &
\textbf{Output (USD/1M tokens)} \\
\hline
GPT-5 Nano          & 0.05 & 0.40  \\
GPT-5               & 1.25 & 10.00 \\
GPT-5.5             & 5.00 & 30.00 \\
Claude Sonnet 4.6   & 3.00 & 15.00 \\
Claude Opus 4.8     & 5.00 & 25.00 \\
\hline
\end{tabular}
\end{table}

\end{document}